\PassOptionsToPackage{table}{xcolor}
\documentclass[letterpaper]{article}
\usepackage[T1]{fontenc}
\usepackage{iclr2027_conference,times}
\usepackage{amsmath,amssymb,amsthm}
\usepackage{graphicx,booktabs,array,wrapfig}
\usepackage[table]{xcolor}
\usepackage[breakable,skins]{tcolorbox}
\usepackage{algorithm,algpseudocode,pifont}
\usepackage{hyperref}
\hypersetup{
  hidelinks,
  pdftitle={Emergent Communication Topologies from Local Reasoning Refinements in Multi-Agent Systems},
  pdfauthor={Yuqi Cheng, Boshuai Zhang, Li Yijin, Chandra Sekhar Reddy Edula, Xiuwei Zhang}
}
\iclrfinalcopy
\ificlrfinal
\fi

\definecolor{best}{RGB}{248,215,218}
\definecolor{second}{RGB}{207,226,255}
\definecolor{groupgray}{gray}{0.92}
\newcommand{\bestcell}[1]{\cellcolor{best}#1}
\newcommand{\secondcell}[1]{\cellcolor{second}#1}
\definecolor{loritcaseblue}{HTML}{294C62}
\definecolor{loritcasegreen}{HTML}{196856}

\newtcolorbox{loritcase}{
  enhanced,
  breakable,
  colback=black!2,
  colframe=loritcaseblue,
  colbacktitle=loritcaseblue,
  coltitle=white,
  title={Case study: A useful correction from an imperfect state},
  fonttitle=\small\bfseries,
  fontupper=\small,
  boxrule=0.5pt,
  arc=1.5mm,
  left=8pt,right=8pt,top=7pt,bottom=7pt,
  before skip=8pt,after skip=8pt,
  before upper={\setlength{\parindent}{0pt}\setlength{\parskip}{4pt}}
}

\title{\fontsize{14.5}{17.5}\selectfont Emergent Communication Topologies from\\
Local Reasoning Refinements in Multi-Agent Systems}

\author{%
  \makebox[\dimexpr\textwidth-2\tabcolsep\relax][s]{%
  Yuqi Cheng\textsuperscript{1}\hfill
  Boshuai Zhang\textsuperscript{2}\hfill
  Li Yijin\textsuperscript{3}\hfill
  Chandra Sekhar Reddy Edula\textsuperscript{1}\hfill
  Xiuwei Zhang\textsuperscript{1}}\\[3pt]
  \textsuperscript{1}Georgia Institute of Technology, USA\\
  \textsuperscript{2}University of California, San Diego, USA\\
  \textsuperscript{3}Tongji University, China\\[2pt]
  \texttt{\{ycheng430,cedula3,xiuwei.zhang\}@gatech.edu, boz030@ucsd.edu}%
}
\begin{document}
\maketitle

\begin{abstract}
\vspace{-2pt}
Effective collaboration in Large Language Model (LLM)-based multi-agent systems (MAS) requires communication that adapts to how agents can improve one another's evolving reasoning. However, existing approaches based on task or query information or overall agent assessments do not directly identify which reasoning states can provide useful corrections to a particular peer. We introduce \textbf{refinement-specific communication} and instantiate it in \textbf{\textsc{LoRIT}}, a training-free framework that organizes communication around directional, recipient-specific opportunities for reasoning improvement. Agents assess how their current reasoning states can correct or complete one another, and these local relations induce a global communication structure that accommodates mutual refinement and evolves with reasoning. This couples reasoning updates with topology self-adaptation without imposing a global agent ranking or optimizing a separate graph-level objective. Experiments across diverse reasoning and coding tasks demonstrate broad improvements over single-agent and multi-agent baselines with both weak and strong LLM backbones. With stronger refinement assessment, \textsc{LoRIT} enables groups of smaller models to achieve collective performance comparable to or exceeding that of larger single-agent models. These results highlight the potential of refinement-specific communication to turn complementary information in imperfect individual solutions into stronger collective reasoning.
\end{abstract}

\vspace{-8pt}
\section{Introduction}
\vspace{-2pt}
\label{sec:introduction}

Large language models (LLMs) \citep{qwen2025qwen25technicalreport,singh2025openai}
can work together in multi-agent systems (MAS) by exploring different solutions
and revising their reasoning in light of one another's work
\citep{wu2023autogen,chan2024chateval,liu2025breaking}.
Communication can also spread errors. Agents may converge on a shared
mistake before exploring alternative solutions, or repeatedly exchange
information they already have \citep{shen2025understanding,zhang2025cut}.
Which peers should an agent consult as its solution evolves?

\begin{wrapfigure}{r}{0.34\textwidth}
    \centering
    \vspace{-20pt}
    \includegraphics[width=1\linewidth]{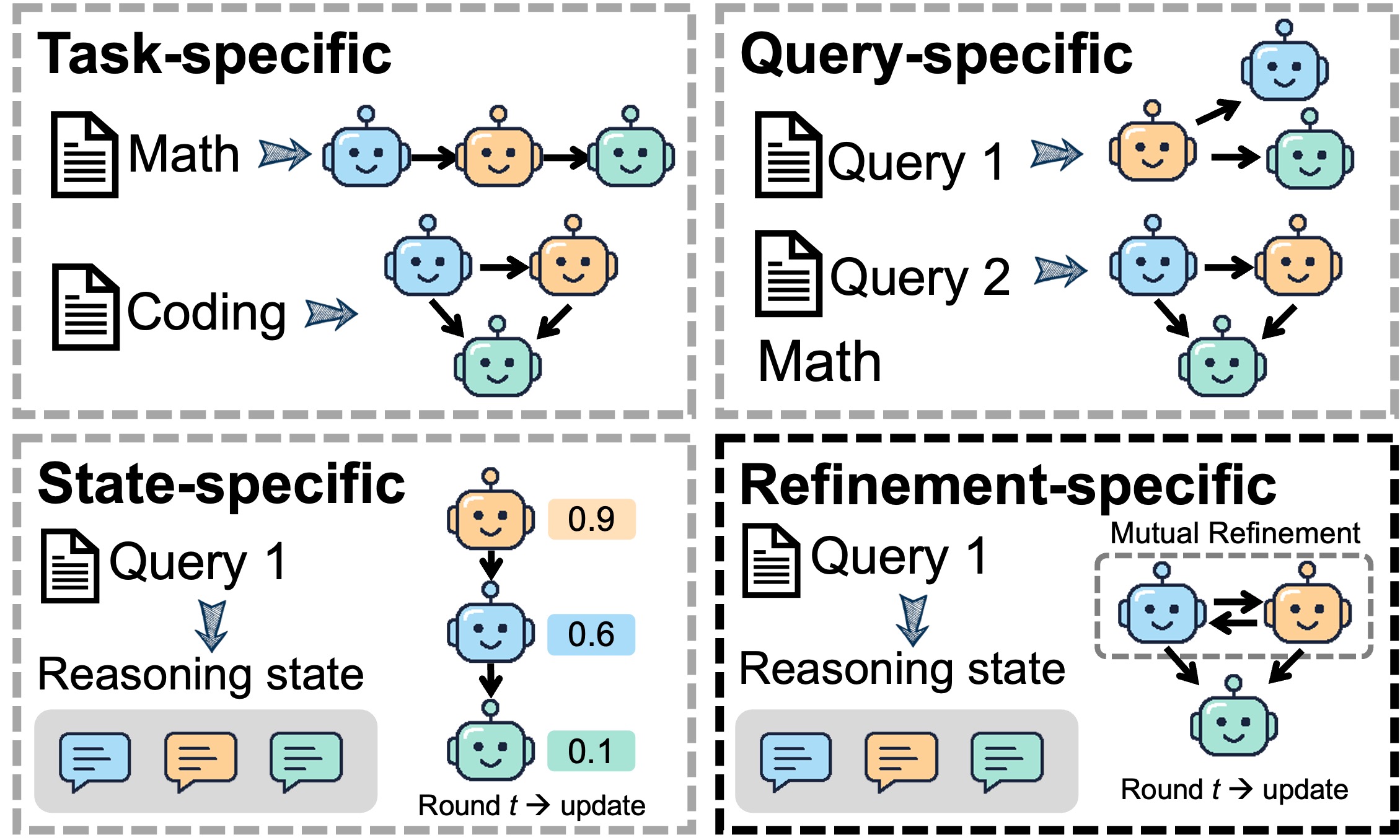}
    \vspace{-17pt}
    \caption{Comparison of communication topology paradigms.}
    \vspace{-6pt}
    \label{fig:paradigms}
\end{wrapfigure}
The communication topology determines which agents exchange information.
Early systems often reused a fixed pattern, such as a sequential workflow
or an all-to-all debate, across queries \citep{qian2024chatdev,du2023improving}.
Such patterns can expose agents to irrelevant messages and amplify errors
\citep{zhang2025cut}. Researchers have explored a range of alternatives,
from \textbf{task-specific} structures \citep{qian2025scaling} to
\textbf{query-specific} topologies. These methods learn or optimize graphs
\citep{zhuge2024language,liu2023dynamic,zhang2025multi}, prune connections
or agents \citep{zhang2025cut,wang2025agentdropout}, or generate a graph
for the problem at hand \citep{sun2026topodim,li2026assemble}.

Even for the same query, agents can produce different solutions across runs.
As they revise their answers, the help each agent needs can change.
\textbf{State-specific} approaches adapt communication to the responses
agents actually produce. For example, SelfOrg uses contribution scores
to reorganize agents during inference \citep{tastan2026stochastic}.

The value of a response also depends on its recipient.
An agent whose solution agrees with the group may have little to add to
a particular peer's reasoning. A lower-scoring agent may have spotted
exactly the constraint that peer missed, even if its own final answer
is wrong. This distinction matters on difficult problems, where several
agents may share an error, and in open-ended tasks such as scientific
discovery, where alternative hypotheses merit further investigation.
Corrections can also be reciprocal. One agent may catch an arithmetic
error in a peer's solution, and that peer may spot a flaw in the first
agent's assumptions. These observations motivate our research question.
\begin{center}
\vspace{-2pt}
\emph{How can local reasoning refinements support collaboration and induce a global communication topology that accommodates complementary perspectives and cyclic refinement relations?}
\vspace{-2pt}
\end{center}

We propose \textbf{refinement-specific communication}
(Figure~\ref{fig:paradigms}). At each round, we assess whether one
agent's reasoning can correct an error, supply a missing step, or
resolve an ambiguity in another agent's solution.
Our training-free framework, \textbf{\textsc{LoRIT}}
(\emph{\textbf{Lo}cal \textbf{R}efinement-\textbf{I}nduced \textbf{T}opology}),
uses these directional judgments to construct the communication graph
that guides the next round of revisions. Assessing each direction
independently allows agents to help each other and to form cycles of
refinement. The judgments determine the topology directly, eliminating
the need to rank agents, score candidate graphs, tune sparsity parameters,
or train an edge-selection policy.

We make three contributions.
\begin{enumerate}
\vspace{-5pt}
    \item We introduce \textbf{refinement-specific communication} and formalize how directional judgments about the usefulness of one reasoning state to another induce a global communication structure.

    \item We develop \textbf{\textsc{LoRIT}}, which reconstructs this structure as agents revise their reasoning. We prove that its component graph uses the fewest edges needed to preserve component reachability and that its execution graph preserves reachability among agents.

    \item We evaluate \textbf{\textsc{LoRIT}} across multiple LLM backbones on reasoning and coding benchmarks. We find consistent gains over a range of single-agent and multi-agent baselines and trace how agents use one another's reasoning to correct errors.
\end{enumerate}
\vspace{-6pt}
\section{LoRIT}
\label{sec:LoRIT}
\begin{figure}[t]
  \centering
  \includegraphics[width = 0.98\textwidth]{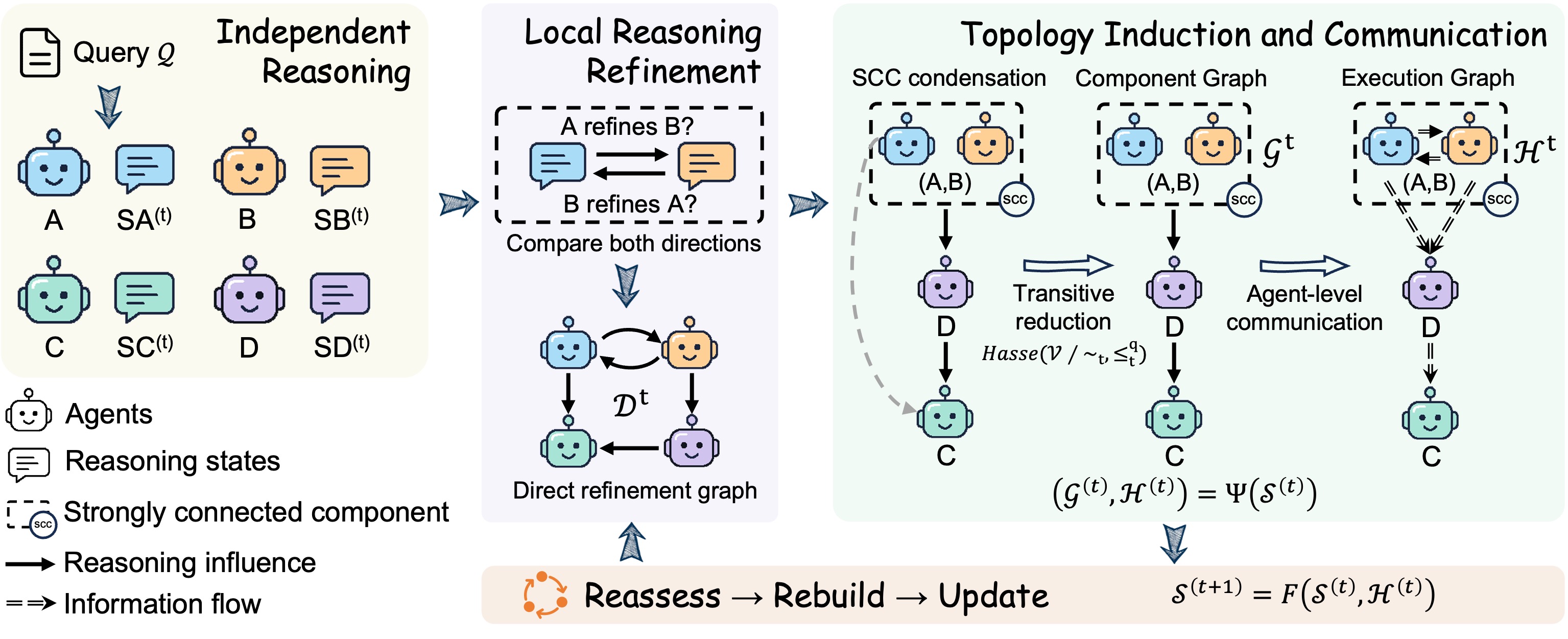}
  \vspace{-13pt}
  \caption{Overview of \textsc{LoRIT}. Given a query $Q$, agents independently generate initial reasoning states. The refinement graph $\mathcal{D}^{(t)}$ induces a component topology $\mathcal{G}^{(t)}$ through SCC condensation and transitive reduction. Its agent-level expansion $\mathcal{H}^{(t)}$ guides synchronous reasoning updates, followed by topology re-induction and evolution.}
  \vspace{-5pt}
  \label{fig:overview}
\end{figure}

\vspace{-5pt}
Figure~\ref{fig:overview} illustrates one round of \textsc{LoRIT}.
The system groups mutually reachable agents into strongly connected
components (SCCs), then applies transitive reduction to the graph of
components. It expands the resulting graph into communication links
between agents, who revise their reasoning simultaneously.
\textsc{LoRIT} rebuilds the graph after each update and uses the source
components of the final graph to select states for the final answer.
\vspace{-6pt}
\subsection{Local Reasoning Refinement}
\label{sec:refinement}

Given a query $Q$, we consider $N$ LLM agents
$\mathcal{A}=\{A_1,\ldots,A_N\}$, each of which initially solves $Q$
independently. At collaboration round $t$, agent $A_i$ maintains a reasoning
state $S_i^{(t)}=(a_i^{(t)},r_i^{(t)})$, consisting of its answer and
reasoning trace, and
$\mathcal{S}^{(t)}=\{S_1^{(t)},\ldots,S_N^{(t)}\}$ denotes the collection of
current states. Independent initialization preserves diverse reasoning
trajectories before communication begins, exposing different hypotheses,
derivations, and potential failure modes.

\vspace{-6pt}
\paragraph{Directional refinement.}
We say that $S_i^{(t)}$ refines $S_j^{(t)}$, written
$S_i^{(t)}\succ_t S_j^{(t)}$, if it provides information that can concretely
improve $S_j^{(t)}$, e.g., by correcting an error, supplying a missing step,
identifying an overlooked constraint, or resolving an inconsistency.
Even when the two answers agree, the source state must contribute a
specific improvement to the recipient's reasoning.
For each pair of states, the backbone LLM evaluates the two directions
independently using a structured comparison prompt.
\begin{equation}
    R_t(i,j)
    =
    \text{\bfseries 1}\!\left[S_i^{(t)}\succ_t S_j^{(t)}\right],
    \qquad
    R_t(j,i)
    =
    \text{\bfseries 1}\!\left[S_j^{(t)}\succ_t S_i^{(t)}\right]
    \label{eq:relation_operator}
\end{equation}
Both directions may hold when two states provide complementary refinements, while neither needs to hold when no useful refinement exists. We set $R_t(i,i)=0$. These judgments induce the direct refinement graph $\mathcal{D}^{(t)}=(\mathcal{V},\mathcal{E}_{\mathrm{ref}}^{(t)})$, where
$\mathcal{V}=\{1,\ldots,N\}$ and
\begin{equation}
    (i,j)\in\mathcal{E}_{\mathrm{ref}}^{(t)}
    \quad\Longleftrightarrow\quad
    R_t(i,j)=1.
    \label{eq:refinement_edge}
\end{equation}
Each edge records a positive judgment for a particular recipient.
The same argument may fill a gap in one agent's reasoning and add
nothing to another's. These local judgments can form cycles and can
violate transitivity. \textsc{LoRIT} derives the global structure from
reachability in the resulting graph. Appendix~\ref{app:refinement_validation}
compares the judgments with human annotations and evaluates their
robustness and utility through perturbation tests and paired reasoning updates.
\vspace{-3pt}
\subsection{Reasoning-Induced Communication Topology}
\label{sec:topology}

The direct refinement graph $\mathcal{D}^{(t)}$ may contain cycles and
transitively redundant edges. Sending messages along every edge can
increase token use and amplify errors. \textsc{LoRIT} uses directed
reachability to identify groups of mutually dependent agents and
determine which groups should communicate directly.

\vspace{-5pt}
\paragraph{From refinement reachability to a partial order.}
For $i,j\in\mathcal{V}$, define
\begin{equation}
    i\preceq_t j
    \quad\Longleftrightarrow\quad
    i=j
    \;\text{ or }\;
    i\leadsto j
    \text{ in }\mathcal{D}^{(t)}
    \label{eq:reachability_preorder}
\end{equation}
where $i\leadsto j$ denotes directed reachability. This relation forms a
preorder. Mutual reachability,
$i\sim_t j$ iff $i\preceq_t j$ and $j\preceq_t i$, partitions
$\mathcal{D}^{(t)}$ into SCCs. Let
$q_t(i)=[i]_t$ denote the corresponding quotient map. The induced relation
\begin{equation}
    [i]_t\preceq_t^q[j]_t
    \quad\Longleftrightarrow\quad
    i\preceq_t j
\end{equation}
forms a partial order over the SCCs.

Agents in the same SCC can reach one another through directed paths.
They may hold different views, and some pairs may be connected only
indirectly. Nontrivial SCCs capture cyclic refinement
dependencies. Treating each SCC as a single node yields an acyclic
component graph while preserving the individual states for communication.

\paragraph{Minimal component topology.}
\textsc{LoRIT} retains only the cover relations of this quotient partial order,
yielding
\begin{equation}
    \boxed{
    \mathcal{G}^{(t)}
    =
    \operatorname{Hasse}
    (\mathcal{V}/{\sim_t},\preceq_t^q)
    =
    \operatorname{TR}
    \left(
        \operatorname{Condensation}(\mathcal{D}^{(t)})
    \right)
    }
    \label{eq:hasse_topology}
\end{equation}
where $\operatorname{TR}$ denotes transitive reduction
\citep{aho1972transitive}. Thus, $\mathcal{G}^{(t)}$ contains only the
immediate dependencies of the quotient refinement order while preserving its
reachability. For the fixed quotient node set, it is the unique minimum-edge
graph satisfying
\begin{equation}
    \operatorname{Reach}(\mathcal{G}^{(t)})
    =
    \operatorname{Reach}
    \left(
        \operatorname{Condensation}(\mathcal{D}^{(t)})
    \right)
    \label{eq:component_reachability}
\end{equation}
Transitive reduction removes a direct link whenever another path
already connects the same two components. The refinement graph
uniquely determines the remaining links, so the procedure requires
no additional edge scores or sparsity parameters. The minimum-edge
guarantee applies to component reachability. The content that reaches
a recipient depends on how intermediate agents revise their reasoning,
and total token cost also depends on the judgments and updates.
Appendix~\ref{app:proofs} gives the formal statements and proofs.

\vspace{-3pt}
\subsection{Communication and Topology Co-Evolution}
\label{sec:coevolution}

To specify which states each agent receives, we expand the component
topology $\mathcal{G}^{(t)}$ into an execution graph
$\mathcal{H}^{(t)}=(\mathcal{V},\mathcal{E}_{\mathcal H}^{(t)})$.

\paragraph{Agent-level communication.}
Within each SCC, \textsc{LoRIT} retains the original refinement edges. Across two
components connected by a Hasse edge, all states in the upstream component
are exposed to all agents in the downstream component:
\begin{equation}
\begin{aligned}
    \mathcal{E}_{\mathcal H}^{(t)}
    ={}&
    \{(i,j)\in\mathcal{E}_{\mathrm{ref}}^{(t)}:
      q_t(i)=q_t(j)\}
    \\
    &\cup
    \{(i,j):
      (q_t(i),q_t(j))\in\mathcal{E}(\mathcal{G}^{(t)})\}
\end{aligned}
\label{eq:execution_graph}
\end{equation}
Thus $\mathcal{D}^{(t)}$ records pairwise refinement judgments,
$\mathcal{G}^{(t)}$ orders the components, and $\mathcal{H}^{(t)}$
determines which agents exchange messages. The expansion preserves
reachability between agents in the original refinement graph.
\begin{equation}
    \boxed{
    \operatorname{Reach}(\mathcal{H}^{(t)})
    =
    \operatorname{Reach}(\mathcal{D}^{(t)})
    }
    \label{eq:agent_reachability}
\end{equation}
Appendix~\ref{app:proofs} gives the proof. At round $t$, all agents
update synchronously. Agent $A_j$ uses its own state and those of its
incoming neighbors,
\begin{equation}
    S_j^{(t+1)}
    =
    F\left(
        S_j^{(t)},
        \{S_i^{(t)}:
        i\in\mathcal{N}^{-}_{\mathcal{H}^{(t)}}(j)\}
    \right)
    \label{eq:reasoning_update}
\end{equation}
where the backbone LLM implements $F$ by evaluating the incoming
reasoning in the context of $Q$ and revising the recipient's solution.
Since all agents read from the same snapshot, information can travel
at most one edge per update.

\paragraph{Reasoning--topology co-evolution.}
Reasoning revision changes the states from which the topology was induced.
\textsc{LoRIT} therefore re-evaluates the refinement relations and reconstructs the
communication structure after each round:
\begin{equation}
    \boxed{
    (\mathcal{G}^{(t)},\mathcal{H}^{(t)})
    =
    \Psi(\mathcal{S}^{(t)}),
    \qquad
    \mathcal{S}^{(t+1)}
    =
    F(\mathcal{S}^{(t)},\mathcal{H}^{(t)}).
    }
    \label{eq:coupled_dynamics}
\end{equation}
The process runs for at most $T$ updates. \textsc{LoRIT} stops early
when the execution graph has the same edge set in two consecutive rounds.
\vspace{-10pt}
\subsection{Final Response Aggregation}
\label{sec:aggregation}

For the readout equations, let $T$ denote the last completed round,
including when the process stops early. We use the source components
of the final graph to select candidate states. Let
\begin{equation}
    \mathcal{M}^{(T)}
    =
    \left\{
        C\in\mathcal{V}/{\sim_T}:
        \deg_{\mathcal{G}^{(T)}}^{-}(C)=0
    \right\}
    \label{eq:maximal_components}
\end{equation}
denote the components with no incoming edges. For these components,
the judge identified no further refinement from an outside agent.
\textsc{LoRIT} collects their states and applies the readout function
\begin{equation}
    \hat{a}
    =
    \rho\left(
        \left\{
        S_i^{(T)}:
        q_T(i)\in\mathcal{M}^{(T)}
        \right\}
    \right),
    \label{eq:final_readout}
\end{equation}
where $\rho$ resolves disagreements by examining the reasoning behind each candidate answer. The same backbone LLM performs the readout. If the pool contains a single state, \textsc{LoRIT} returns
its answer directly. Appendix~\ref{app:implementation} provides the
prompts and implementation details.
\vspace{-3pt}
\section{Experiments}
\vspace{-3pt}
\subsection{Experimental Setup}

\paragraph{Benchmarks.}
We evaluate \textsc{LoRIT} on benchmarks spanning \textbf{math}, \textbf{science}, \textbf{general knowledge}, and \textbf{coding}. \(\blacksquare\) \textbf{Math reasoning benchmarks} include
GSM8K~\citep{cobbe2021training}, GSM-Hard~\citep{gao2023pal},
AQUA-RAT~\citep{ling2017program}, and AIME-2023, AIME-2024, and AIME-2025~\citep{aime25}. \(\blacksquare\) \textbf{Scientific reasoning benchmark} includes  GPQA-Diamond~\citep{rein2023gpqa}, \(\blacksquare\) \textbf{General knowledge benchmarks} include MMLU~\citep{hendrycks2021measuring} and MMLU-Pro~\citep{wang2024mmlu}, and \(\blacksquare\) \textbf{Coding benchmarks} include HumanEval~\citep{chen2021evaluating}
and the coding scenario of MultiAgentBench~\citep{zhu2025multiagentbench} (MAB-Coding). Detailed evaluation metrics are provided in Appendix~\ref{app:baseline}.

\paragraph{Backbone LLMs and baselines.}
We conduct our experiments using 9 LLM backbones: \texttt{Qwen3-\{0.6B, 1.7B, 4B, 8B, 14B, 30B-A3B\}}~\citep{yang2025qwen3}, \texttt{GLM-4-9B}~\citep{glm2024chatglm}, \texttt{Mistral3-8B}~\citep{liu2026ministral} and \texttt{GPT-5 mini}~\citep{singh2025openai}.  Meanwhile, \texttt{GPT-5}~\citep{singh2025openai}, \texttt{GPT-4.1, GPT-4.1-mini}~\citep{openai2025gpt41}, and \texttt{DeepSeek-V3.2}~\citep{deepseek2025v32} are used for benchmarking only. The default maximum generation length is 8192 tokens, with a sampling temperature of 0.5. Our single-agent baselines include \textbf{Single Agent}, \textbf{Chain-of-Thought (CoT)} prompting~\citep{wei2022chain} and \textbf{Self-Consistency}~\citep{wang2022self}. Multi-agent baselines include \textbf{Full-Mesh}, \textbf{DyLAN}~\citep{liu2023dynamic}, \textbf{MacNet}~\citep{qian2025scaling}, \textbf{G-Designer}~\citep{zhang2024g}, \textbf{TopoDIM}~\citep{sun2026topodim}, and \textbf{SelfOrg}~\citep{tastan2026stochastic}. Appendices~\ref{app:implementation} and~\ref{app:baseline} describe the implementation of \textsc{LoRIT} and the baselines, respectively.

\vspace{-5pt}
\subsection{Main Baseline Results}
\vspace{-5pt}

Table~\ref{tab:main_results} presents the baseline results across three backbone scales. \ding{202} With a relatively weak backbone LLM, Qwen3-1.7B, coordination is particularly challenging because agents must identify useful corrections among imperfect reasoning states despite their limited individual capabilities. In this setting, \textsc{LoRIT} achieves an average score of 57.62, outperforming the strongest baseline by 4.85 points and ranking first on eight of the nine benchmarks. \ding{203} With Qwen3-8B, \textsc{LoRIT} achieves the best performance on all nine benchmarks, reaching an average score of 71.04 with a 5.60-point advantage over the strongest baseline. The gains are notable on challenging reasoning tasks: \textsc{LoRIT} improves over the best baseline by 3.94, 5.55, and 5.05 percentage points on GSM-Hard, AIME, and GPQA, respectively. The benefits also extend to knowledge and coding, with gains of 8.14 percentage points on MMLU-Pro and 1.87 percentage points in HumanEval pass@1. \ding{204} \textsc{LoRIT} remains effective with the large backbone LLM Qwen3-30B-A3B, achieving the highest score on all nine benchmarks and an average score of 74.74, exceeding the strongest baseline by 3.63 points. On AIME, it reaches 36.67\%, a gain of 7.78 percentage points over the best baseline. It also achieves the highest MAB-Coding score of 45.00, improving over the strongest baseline by 1.75 points. These results show that refinement-specific communication benefits both limited-capability agents and stronger backbones across diverse reasoning and coding tasks.

\begin{table}[t]
\centering
\caption{Main results on reasoning and coding benchmarks with different scales of backbone LLMs (\texttt{Qwen3-1.7B, 8B and 30B-A3B}). Best and second-best available results within each backbone block are highlighted with \colorbox{best}{red} and \colorbox{second}{blue} backgrounds, respectively. We report accuracy on reasoning benchmarks, pass@1 on HumanEval, and benchmark scores on MAB-Coding. Avg.\ denotes the average accuracy across all benchmarks. Higher values indicate better performance.}
\label{tab:main_results}
\vspace{4pt}

\fontsize{6}{7}\selectfont
\renewcommand{\arraystretch}{0.98}
\setlength{\tabcolsep}{1pt}
\setlength{\aboverulesep}{0pt}
\setlength{\belowrulesep}{0pt}

\resizebox{\textwidth}{!}{
\begin{tabular}{lcccccccccc}
\toprule

\rowcolor{gray!35}
\multicolumn{11}{c}{\textbf{Backbone LLM: Qwen3-1.7B (Small)}} \\
\midrule

\multicolumn{1}{c}{Method}
& GSM8K
& GSM-Hard
& AQUA-RAT
& AIME
& GPQA
& MMLU
& MMLU-Pro
& HumanEval
& MAB-Coding
& Avg. \\

\midrule

\rowcolor{gray!15}
\multicolumn{11}{l}{\textit{Single-Agent Reasoning}} \\

Single Agent
& 80.29 & 52.97 & 75.98 & 8.89
& 26.77 & 60.90 & 44.39
& 62.73 & 16.13 & 47.67 \\

CoT~\citep{wei2022chain}
& 78.24 & 53.07 & 70.08 & 11.11
& 30.30 & 62.45 & 45.22
& 62.73 & 17.38 & 47.84 \\

Self-Consistency~\citep{wang2022self}
& 81.85 & 56.08 & 78.52 & \secondcell{14.44}
& 35.35 & 64.85 & 49.79
& 66.46 & 15.50 & 51.43 \\

\midrule

\rowcolor{gray!15}
\multicolumn{11}{l}{\textit{Multi-Agent Reasoning}} \\

Full-Mesh
& \secondcell{82.49}
& 58.23
& \bestcell{79.13}
& 8.89
& 33.33
& 63.98
& 50.37
& 60.87 & 18.13 & 50.60 \\

DyLAN~\citep{liu2023dynamic}
& 77.36 & 55.84 & 75.25 & 7.78 & 34.85 & 61.58 & 50.54
& 67.08 & 17.88 & 49.80 \\

MacNet~\citep{qian2025scaling}
& 75.00 & 52.50 & 74.58 & 7.78 & 37.37 & 64.51 & 51.12
& \secondcell{68.18} & 18.63 & 49.96 \\

G-Designer~\citep{zhang2024g}
& 78.89 & \secondcell{59.65} & 76.48 & 5.56 & 30.81 & 68.25 & 53.62
& 67.08 & 18.63 & 51.00 \\

TopoDIM~\citep{sun2026topodim}
& 76.54 & 57.86 & 76.14 & 11.11 & 35.86 & 56.77 & 49.04
& 64.60 & 17.75 & 49.52 \\

SelfOrg~\citep{tastan2026stochastic}
& 80.81 & 56.90 & 74.18 & 12.22 & \secondcell{39.90} & \secondcell{68.69} & \secondcell{55.61} & 67.70 & \secondcell{18.88} & \secondcell{52.77} \\

\midrule

\rowcolor{gray!15}
\multicolumn{11}{l}{\textit{Ours}} \\

\textbf{\textsc{LoRIT}}
& \bestcell{83.11}
& \bestcell{64.31}
& \secondcell{79.05}
& \bestcell{18.89}
& \bestcell{43.94}
& \bestcell{72.76}
& \bestcell{62.51}
& \bestcell{72.05} & \bestcell{22.00} & \bestcell{57.62} \\

\midrule
\midrule
\midrule

\rowcolor{gray!35}
\multicolumn{11}{c}{\textbf{Backbone LLM: Qwen3-8B (Medium)}} \\
\midrule

\multicolumn{1}{c}{Method}
& GSM8K
& GSM-Hard
& AQUA-RAT
& AIME
& GPQA
& MMLU
& MMLU-Pro
& HumanEval
& MAB-Coding
& Avg. \\
\midrule

\rowcolor{gray!15}
\multicolumn{11}{l}{\textit{Single-Agent Reasoning}} \\

Single Agent
& 90.83 & 63.91 & 81.10 & 13.33
& 43.43 & 77.15 & 64.67
& 86.96 & 33.88 & 61.70 \\

CoT~\citep{wei2022chain}
& 86.58 & 61.64 & 83.46 & 23.33
& 47.47 & 78.65 & 64.84
& 85.09 & 33.00 & 62.67 \\

Self-Consistency~\citep{wang2022self}
& 91.58 & 66.48 & 84.28 & 21.11
& 48.99 & 78.84 &  68.50
& 88.82 & 35.38 & 64.89 \\

\midrule

\rowcolor{gray!15}
\multicolumn{11}{l}{\textit{Multi-Agent Reasoning}} \\

Full-Mesh
& 86.13 & 61.64 & \secondcell{85.83} & 23.33
& 47.47 & 76.42 & 66.50
& 86.96 & 35.00 & 63.25 \\

DyLAN~\citep{liu2023dynamic}
& 81.57 & \secondcell{68.36} & 83.86 & 23.33
& 48.48 & 76.89 & \secondcell{69.16}
& 87.58 & 38.13 & 64.15 \\

MacNet~\citep{qian2025scaling}
& 90.50 & 66.07 & 78.74 & 23.33
& 43.94 & 78.47 & 60.60
& 81.99 & 37.13 & 62.31 \\

G-Designer~\citep{zhang2024g}
& \secondcell{92.15} & 65.47 & 81.10 & 21.11
& 45.96 & 80.88 & 65.00
& 86.34 & \secondcell{38.88} & 64.10 \\

TopoDIM~\citep{sun2026topodim}
& 83.00 & 59.59 & 79.53 & 20.00
& 39.39 & 72.90 & 61.43
& 80.47 & 36.88 & 59.24 \\

SelfOrg~\citep{tastan2026stochastic}
& 82.50 & 66.81 & 83.07 & \secondcell{25.56}
& \secondcell{50.51} & \secondcell{82.59} & 68.58
& \secondcell{90.68} & 38.63 & \secondcell{65.44} \\

\midrule

\rowcolor{gray!15}
\multicolumn{11}{l}{\textit{Ours}} \\

\textbf{\textsc{LoRIT}}
& \bestcell{94.47}
& \bestcell{72.30}
& \bestcell{89.76}
& \bestcell{31.11}
& \bestcell{55.56}
& \bestcell{85.16}
& \bestcell{77.30}
& \bestcell{92.55} & \bestcell{41.13} & \bestcell{71.04} \\

\midrule
\midrule
\midrule

\rowcolor{gray!35}
\multicolumn{11}{c}{\textbf{Backbone LLM: Qwen3-30B-A3B (Large)}} \\
\midrule

\multicolumn{1}{c}{Method}
& GSM8K
& GSM-Hard
& AQUA-RAT
& AIME
& GPQA
& MMLU
& MMLU-Pro
& HumanEval
& MAB-Coding
& Avg. \\
\midrule

\rowcolor{gray!15}
\multicolumn{11}{l}{\textit{Single-Agent Reasoning}} \\

Single Agent
& 95.24 & 74.40 & 87.80 & 23.33 & 55.56 & 82.07 & 71.32
& 90.06 & 41.50 & 69.03 \\

CoT~\citep{wei2022chain}
& 93.98 & 72.09 & 84.65 & 25.56 & 54.04 & 83.31 & 69.83
& 86.34 & 40.63 & 67.83 \\

Self-Consistency~\citep{wang2022self}
& 95.04 & 74.15 & 86.74 & 23.33
& 56.57 & 81.88 & 71.24
& 91.30 & 41.25 & 69.06 \\

\midrule

\rowcolor{gray!15}
\multicolumn{11}{l}{\textit{Multi-Agent Reasoning}} \\

Full-Mesh
& 94.58 & 71.46 & 86.61 & 25.56
& \secondcell{58.08} & 83.17 & 66.58
& 88.82 & 42.50 & 68.60 \\

DyLAN~\citep{liu2023dynamic}
& 93.25 & 74.57 & 87.54 & 26.67 & 51.01 & 81.43 & \secondcell{75.23}
& 92.55 & 42.13 & 69.38 \\

MacNet~\citep{qian2025scaling}
& 92.36 & 74.02 & 85.89 & 25.56 & 53.03 & 82.98 & 72.49
& 91.30 & 42.63 & 68.92 \\

G-Designer~\citep{zhang2024g}
& 94.85 & \secondcell{75.25} & 83.50 & 22.22 & 54.55 & 84.77 & 71.90
& 90.68 & 43.25 & 69.00 \\

TopoDIM~\citep{sun2026topodim}
& 93.50 & 68.31 & 81.69 & 23.33 & 51.52 & 79.18 & 70.99
& 89.44 & 40.88 & 66.54 \\

SelfOrg~\citep{tastan2026stochastic}
& \secondcell{95.44} & 74.68 & \secondcell{88.58} & \secondcell{28.89} & 57.58 & \secondcell{85.58} & 73.48
& \secondcell{92.55} & \secondcell{43.25} & \secondcell{71.11} \\

\midrule

\rowcolor{gray!15}
\multicolumn{11}{l}{\textit{Ours}} \\

\textbf{\textsc{LoRIT}}
& \bestcell{97.80}
& \bestcell{79.74}
& \bestcell{92.76}
& \bestcell{36.67}
& \bestcell{60.10}
& \bestcell{87.73}
& \bestcell{79.72}
& \bestcell{93.17} & \bestcell{45.00} & \bestcell{74.74} \\

\bottomrule
\end{tabular}
}
\vspace{-10pt}
\end{table}

\subsection{Scaling across LLM Backbones}

\paragraph{Consistent Gains across Scales.} We investigate how refinement-based collaboration scales with individual reasoning capability, particularly when single agents struggle to produce complete and correct solutions. To this end, we evaluate \textsc{LoRIT} across six Qwen3 backbones on challenging mathematical and scientific reasoning benchmarks, GSM-Hard and GPQA, alongside two coding benchmarks, HumanEval and MAB-Coding. Table~\ref{tab:backbone_scaling} demonstrates consistent improvements over single-agent reasoning across all evaluated settings. The gains are particularly substantial for smaller backbones: \textsc{LoRIT} improves GSM-Hard accuracy by \textbf{16.20 percentage points} with Qwen3-0.6B and GPQA accuracy by \textbf{17.17 percentage points} with Qwen3-1.7B. As backbone capability increases, absolute gains on these reasoning benchmarks generally diminish but remain positive. These results highlight the value of refinement-based collaboration in the limited-capability regime, where individual solutions are frequently imperfect, while demonstrating continued benefits as individual reasoning becomes more reliable.

\begin{table}[htbp]
\centering
\vspace{-10pt}
\caption{Performance of \textsc{LoRIT} across Qwen3 backbones.
Gain denotes the absolute improvement over Single Agent:
percentage points for GSM-Hard, GPQA, and HumanEval,
and score points for MAB-Coding.}
\label{tab:backbone_scaling}
\vspace{4pt}
\renewcommand{\arraystretch}{1.05}
\setlength{\tabcolsep}{4pt}
\setlength{\aboverulesep}{0pt}
\setlength{\belowrulesep}{0pt}

\resizebox{\textwidth}{!}{
\begin{tabular}{l*{12}{c}}
\toprule

& \multicolumn{3}{c}{\cellcolor{gray!20}\textbf{GSM-Hard}}
& \multicolumn{3}{c}{\cellcolor{gray!20}\textbf{GPQA}}
& \multicolumn{3}{c}{\cellcolor{gray!20}\textbf{HumanEval}}
& \multicolumn{3}{c}{\cellcolor{gray!20}\textbf{MAB-Coding}} \\

\cmidrule(){2-4}
\cmidrule(){5-7}
\cmidrule(){8-10}
\cmidrule(){11-13}

\multicolumn{1}{c}{Backbone}
& Single Agent & LoRIT & Gain
& Single Agent & LoRIT & Gain
& Single Agent & LoRIT & Gain
& Single Agent & LoRIT & Gain \\
\midrule

0.6B
& 21.03 & \textbf{37.23} & \textcolor{red}{$+16.20$}
& 10.61 & \textbf{26.26} & \textcolor{red}{$+15.65$}
& 26.21 & \textbf{36.65} & \textcolor{red}{$+10.43$}
& 5.12 & \textbf{10.25} & \textcolor{red}{$+5.13$} \\

1.7B
& 52.97 & \textbf{64.31} & \textcolor{red}{$+11.34$}
& 26.77 & \textbf{43.94} & \textcolor{red}{$+17.17$}
& 62.73 & \textbf{72.05} & \textcolor{red}{$+9.32$}
& 16.13 & \textbf{22.00} & \textcolor{red}{$+5.87$} \\

4B
& 56.97 & \textbf{67.02} & \textcolor{red}{$+10.05$}
& 34.85 & \textbf{49.49} & \textcolor{red}{$+14.64$}
& 79.50 & \textbf{86.34} & \textcolor{red}{$+6.84$}
& 27.88 & \textbf{34.88} & \textcolor{red}{$+7.00$} \\

8B
& 63.91 & \textbf{72.30} & \textcolor{red}{$+8.39$}
& 43.43 & \textbf{55.56} & \textcolor{red}{$+12.13$}
& 86.96 & \textbf{92.55} & \textcolor{red}{$+5.59$}
& 33.88 & \textbf{41.13} & \textcolor{red}{$+7.25$} \\

14B
& 67.82 & \textbf{75.13} & \textcolor{red}{$+7.31$}
& 48.48 & \textbf{57.07} & \textcolor{red}{$+8.59$}
& 89.44 & \textbf{93.17} & \textcolor{red}{$+3.73$}
& 35.38 & \textbf{42.75} & \textcolor{red}{$+7.37$} \\

30B-A3B
& 74.40 & \textbf{79.74} & \textcolor{red}{$+5.34$}
& 55.56 & \textbf{60.10} & \textcolor{red}{$+4.54$}
& 90.06 & \textbf{93.17} & \textcolor{red}{$+3.11$}
& 41.50 & \textbf{45.00} & \textcolor{red}{$+3.50$} \\

\bottomrule
\end{tabular}
}
\vspace{-10pt}
\end{table}

\begin{figure}[t]
  \centering
  \includegraphics[width = \textwidth]{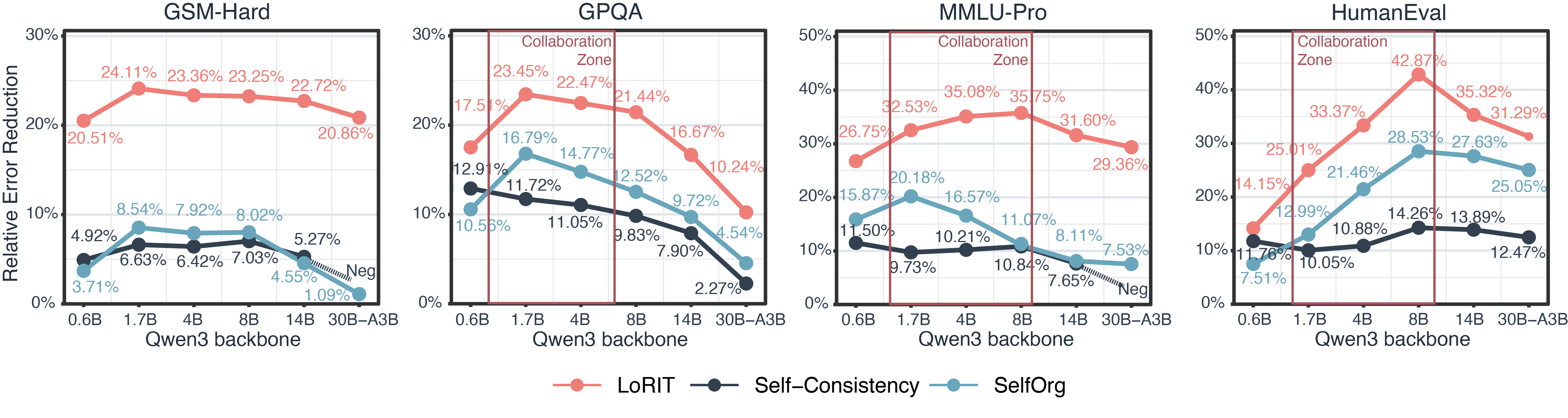}
  \vspace{-12pt}
  \caption{Relative error reduction (RER) of \textsc{LoRIT}, Self-Consistency, and SelfOrg over single-agent reasoning across Qwen3 backbones on four benchmarks. \textit{Neg} denotes negative RER, indicating an increase in error rate relative to the single-agent baseline. Vertical scales differ across panels.}
  \vspace{-10pt}
  \label{fig:rer}
\end{figure}

\paragraph{Relative Error Reduction.}
We report relative error reduction (RER) to quantify the proportional decrease in error rate over single-agent reasoning. For method $m$, we compute $\mathrm{RER}_m =
\frac{a_m-a_{\mathrm{single}}}{1-a_{\mathrm{single}}}$, where $a$ denotes accuracy or pass@1 expressed as a proportion. Self-Consistency provides a baseline for independent sampling and answer aggregation without multi-agent collaboration. Figure~\ref{fig:rer} shows that \textsc{LoRIT} achieves higher RER than both baselines across all evaluated settings.
With Qwen3-8B, \textsc{LoRIT} reaches 35.75\% RER on MMLU-Pro, compared with 10.84\% for Self-Consistency and 11.07\% for SelfOrg; on HumanEval, the corresponding values are 42.87\%, 14.26\%, and 28.53\%. Benefits persist with stronger backbones: \textsc{LoRIT} retains 20.86\% and 29.36\% RER on GSM-Hard and MMLU-Pro with Qwen3-30B-A3B, respectively, while Self-Consistency yields negative RER on both benchmarks. Compared with the relatively smooth RER trends of the communication-free baseline, MAS baselines exhibit task-dependent peaks that mark empirical ranges of particularly strong collaboration gains. We refer to these ranges as \textbf{Collaboration Zone}. For \textsc{LoRIT}, these occur around Qwen3-1.7B to 8B across all four datasets with different tasks.

\begin{wraptable}{r}{0.44\textwidth}
\centering
\vspace{-20pt}
\caption{Graph statistics across Qwen3 backbones.
$\bar{\rho}_D$: refinement edge density in $\mathcal{D}^{(t)}$;
$\bar e_G$: mean component-edge count in $\mathcal{G    }^{(t)}$;
$\bar k$: mean SCC count.}
\label{tab:graph_structure}
\vspace{4pt}

\fontsize{9}{9}\selectfont
\renewcommand{\arraystretch}{1.2}
\setlength{\tabcolsep}{4.3pt}
\setlength{\aboverulesep}{0pt}
\setlength{\belowrulesep}{0pt}

\resizebox{\linewidth}{!}{%
\begin{tabular}{l*{6}{c}}
\toprule

& \multicolumn{3}{c}{
    \cellcolor{gray!20}\textbf{GSM-Hard}}
& \multicolumn{3}{c}{
    \cellcolor{gray!20}\textbf{GPQA}} \\

\cmidrule(){2-4}
\cmidrule(){5-7}

\multicolumn{1}{c}{Backbone}
& $\bar{\rho}_D$ & $\bar e_G$ & $\bar k$
& $\bar{\rho}_D$ & $\bar e_G$ & $\bar k$ \\
\midrule

0.6B
& 0.11 & 5.62 & 7.58
& 0.17 & 5.19 & 7.31 \\

1.7B
& 0.50 & 1.54 & 2.15
& 0.64 & 1.67 & 2.56 \\

4B
& 0.54 & 1.54 & 2.29
& 0.59 & 1.39 & 2.38 \\

8B
& 0.66 & 1.77 & 2.22
& 0.67 & 1.60 & 2.45 \\

14B
& 0.50 & 1.67 & 2.11
& 0.54 & 1.57 & 2.31 \\

30B-A3B
& 0.42 & 1.85 & 2.13
& 0.50 & 1.44 & 2.29 \\

\bottomrule
\end{tabular}%
}
\end{wraptable}
To further examine the structural patterns associated with these Collaboration Zones, we report the edge density of $\mathcal{D}^{(t)}$, the average number of edges in $\mathcal{G}^{(t)}$, and the average number of SCCs in Table~\ref{tab:graph_structure}. On GSM-Hard and GPQA, Qwen3-0.6B produces sparse refinement graphs with densities of 0.11 and 0.17, respectively, and predominantly singleton components, averaging 7.58 and
7.31 SCCs. This limited identified refinement connectivity accompanies RER values below the task-specific peaks. Nevertheless, the high error rates of its single-agent baselines allow even moderate proportional error reductions to translate into large absolute accuracy gains. Across the broader intermediate-scale range from 1.7B to 8B, refinement density increases to 0.50--0.67, while the average number of SCCs falls to approximately two to three. The resulting component topologies contain only 1.39--1.77 edges on average, organizing the denser local relations into mutually reachable groups with few inter-component links. This structural regime overlaps with the Collaboration Zones and is consistent with sufficient reasoning capability enabling agents to provide informative complementary content, recognize recipient-specific corrections, and incorporate them into revised solutions. \textsc{LoRIT} organizes these opportunities through refinement-induced topologies, achieving higher RER than both independent aggregation in Self-Consistency and contribution-guided organization in SelfOrg. These results support grounding communication in concrete opportunities to improve a peer's current reasoning.

\vspace{-5pt}
\subsection{Collaboration with Stronger Judges}
\vspace{-5pt}

Inspired by the Collaboration Zones and their associated graph statistics, we ask whether better refinement assessment can strengthen collaboration among different scales of LLM agents. We hypothesize that, given sufficient reasoning capability, more accurate identification of recipient-specific refinements helps agents exploit complementary information in imperfect reasoning states, enabling collective intelligence to approach or match that of larger models. We test this hypothesis by replacing the backbone-based refinement judge in \textsc{LoRIT} with GPT-5-mini while keeping the reasoning agents unchanged.

\begin{figure}[htbp]
\centering
\vspace{-10pt}
\begin{minipage}[c]{0.48\textwidth}
\centering

\fontsize{7}{8}\selectfont
\renewcommand{\arraystretch}{1}
\setlength{\tabcolsep}{1.4pt}
\setlength{\aboverulesep}{0pt}
\setlength{\belowrulesep}{0pt}

\resizebox{\linewidth}{!}{%
\begin{tabular}{l*{6}{c}}
\toprule

& \multicolumn{3}{c}{
    \cellcolor{gray!20}\textbf{GSM-Hard}}
& \multicolumn{3}{c}{
    \cellcolor{gray!20}\textbf{GPQA}} \\

\cmidrule{2-4}
\cmidrule{5-7}

Scale
& Backbone & GPT-5-mini & Gain
& Backbone & GPT-5-mini & Gain \\
\midrule

0.6B
& 37.23 & \textbf{41.43} & \textcolor{red}{+4.20}
& 26.26 & \textbf{25.25} & \textcolor{blue}{-1.01} \\

1.7B
& 64.31 & \textbf{70.68} & \textcolor{red}{+6.37}
& 43.94 & \textbf{48.48} & \textcolor{red}{+4.54} \\

4B
& 67.02 & \textbf{72.70} & \textcolor{red}{+5.68}
& 49.49 & \textbf{56.06} & \textcolor{red}{+6.57} \\

8B
& 72.30 & \textbf{79.24} & \textcolor{red}{+6.94}
& 55.56 & \textbf{59.09} & \textcolor{red}{+3.53} \\

14B
& 75.13 & \textbf{79.71} & \textcolor{red}{+4.58}
& 57.07 & \textbf{59.09} & \textcolor{red}{+2.02} \\

30B-A3B
& 79.74 & \textbf{81.09} & \textcolor{red}{+1.35}
& 60.10 & \textbf{61.62} & \textcolor{red}{+1.52} \\

\bottomrule
\end{tabular}%
}

\vspace{5pt}
{\small (a) Accuracy (\%)}

\end{minipage}%
\hfill
\begin{minipage}[c]{0.48\textwidth}
\centering

\includegraphics[width=0.95\linewidth]{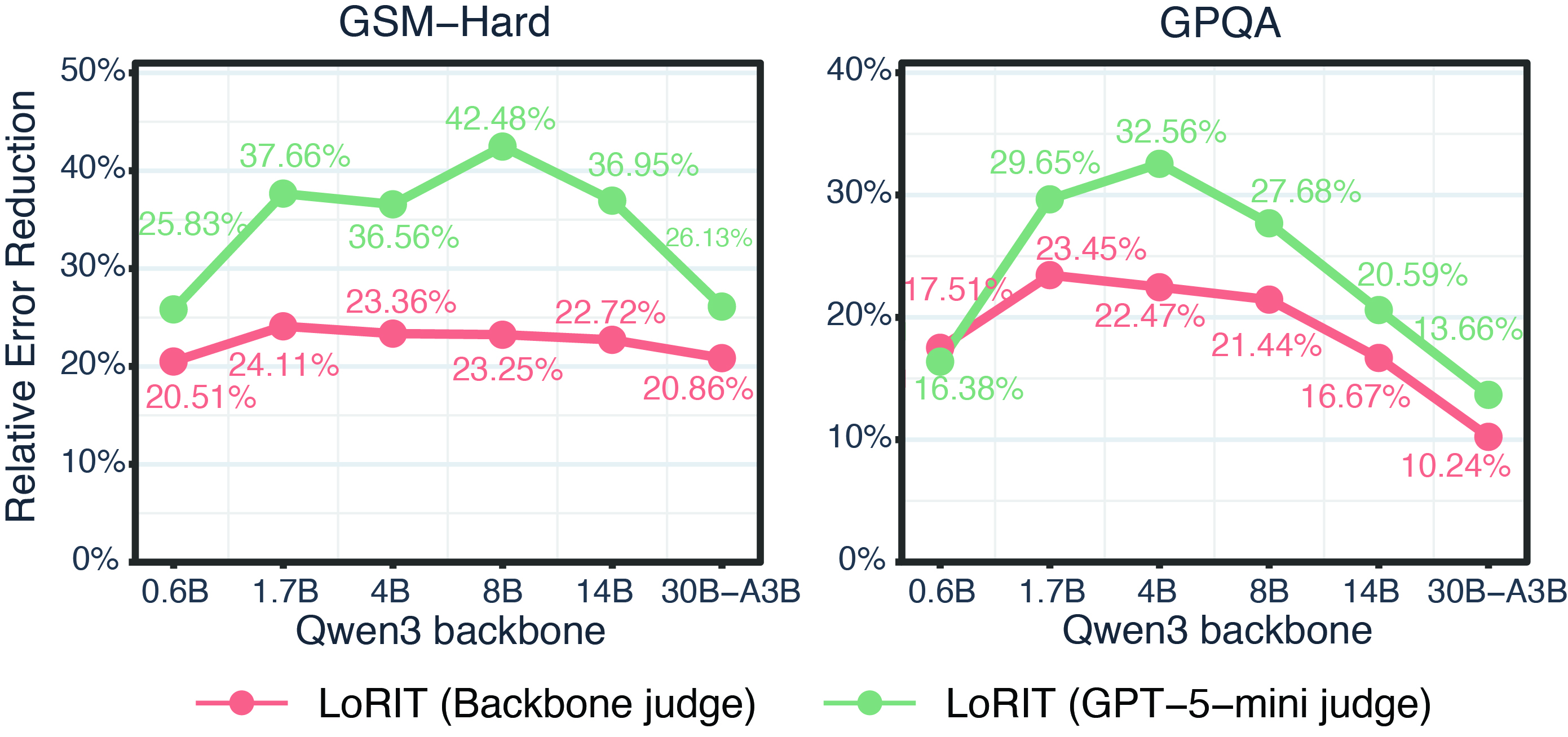}

\vspace{2pt}
{\small (b) Relative error reduction}

\end{minipage}
\vspace{-5pt}
\caption{Effect of refinement judge strength on \textsc{LoRIT}.
(a) Accuracy using the reasoning backbone or GPT-5-mini as
the refinement judge. Gain denotes the absolute improvement
of the GPT-5-mini judge over the backbone judge,
in percentage points.
(b) Relative error reduction on GSM-Hard and GPQA,
computed against the same single-agent baseline
at each backbone scale.}
\vspace{-10pt}
\label{fig:judge_comparison}

\end{figure}

Figure~\ref{fig:judge_comparison} shows accuracy gains
of 6.94 percentage points on GSM-Hard with Qwen3-8B
and 6.57 points on GPQA with Qwen3-4B.
A human audit of shared Qwen3-8B states further shows
that GPT-5-mini improves refinement-detection F1
by 6.80 and 10.97 points, respectively
(Appendix~\ref{app:refinement_validation}).
These results support better refinement assessment
as a means of strengthening collaboration while
keeping the reasoning agents unchanged.

\begin{wraptable}{r}{0.62\textwidth}
\centering
\vspace{-20pt}
\caption{Graph statistics of \textsc{LoRIT} with GPT-5-mini as the refinement judge. Subscripts indicate increases (red) or decreases (blue) relative to using the reasoning backbone as the judge in Table~\ref{tab:graph_structure}.}
\label{tab:graph_structure_gpt}
\vspace{4pt}

\fontsize{6}{6}\selectfont
\renewcommand{\arraystretch}{1.2}
\setlength{\tabcolsep}{1pt}
\setlength{\aboverulesep}{0pt}
\setlength{\belowrulesep}{0pt}

\resizebox{\linewidth}{!}{%
\begin{tabular}{l*{6}{c}}
\toprule

& \multicolumn{3}{c}{
    \cellcolor{gray!20}\textbf{GSM-Hard}}
& \multicolumn{3}{c}{
    \cellcolor{gray!20}\textbf{GPQA}} \\

\cmidrule(){2-4}
\cmidrule(){5-7}

\multicolumn{1}{c}{Backbone}
& $\bar{\rho}_D$ & $\bar e_G$ & $\bar k$
& $\bar{\rho}_D$ & $\bar e_G$ & $\bar k$ \\
\midrule

0.6B
& $0.20_{(\textcolor{red}{\uparrow0.09})}$ & $3.36_{(\textcolor{blue}{\downarrow2.26})}$ & $4.47_{(\textcolor{blue}{\downarrow3.11})}$
& $0.30_{(\textcolor{red}{\uparrow0.13})}$ & $3.55_{(\textcolor{blue}{\downarrow1.64})}$ & $4.19_{(\textcolor{blue}{\downarrow 3.12})}$ \\

1.7B
& $0.26_{(\textcolor{blue}{\downarrow0.24})}$ & $3.28_{(\textcolor{red}{\uparrow1.74})}$ & $4.19_{(\textcolor{red}{\uparrow2.04})}$
& $0.29_{(\textcolor{blue}{\downarrow0.35})}$ & $3.85_{(\textcolor{red}{\uparrow2.18})}$ & $4.52_{(\textcolor{red}{\uparrow1.96})}$ \\

4B
& $0.22_{(\textcolor{blue}{\downarrow0.32})}$ & $3.04_{(\textcolor{red}{\uparrow1.50})}$ & $4.30_{(\textcolor{red}{\uparrow2.01})}$
& $0.23_{(\textcolor{blue}{\downarrow0.36})}$ & $3.04_{(\textcolor{red}{\uparrow1.65})}$ & $4.29_{(\textcolor{red}{\uparrow1.91})}$ \\

8B
& $0.24_{(\textcolor{blue}{\downarrow0.42})}$ & $3.15_{(\textcolor{red}{\uparrow1.38})}$ & $4.42_{(\textcolor{red}{\uparrow2.20})}$
& $0.25_{(\textcolor{blue}{\downarrow0.42})}$ & $2.98_{(\textcolor{red}{\uparrow1.38})}$ & $4.50_{(\textcolor{red}{\uparrow2.05})}$ \\

14B
& $0.20_{(\textcolor{blue}{\downarrow0.30})}$ & $3.09_{(\textcolor{red}{\uparrow1.42})}$ & $4.35_{(\textcolor{red}{\uparrow2.24})}$
& $0.18_{(\textcolor{blue}{\downarrow0.36})}$ & $2.77_{(\textcolor{red}{\uparrow1.20})}$ & $4.43_{(\textcolor{red}{\uparrow2.12})}$ \\

30B-A3B
& $0.22_{(\textcolor{blue}{\downarrow0.20})}$ & $3.21_{(\textcolor{red}{\uparrow1.36})}$ & $4.45_{(\textcolor{red}{\uparrow2.32})}$
& $0.16_{(\textcolor{blue}{\downarrow0.34})}$ & $2.55_{(\textcolor{red}{\uparrow1.11})}$ & $4.57_{(\textcolor{red}{\uparrow2.28})}$ \\

\bottomrule
\end{tabular}%
}
\end{wraptable}
Table~\ref{tab:graph_structure_gpt} reports the corresponding graph statistics. For backbones from 1.7B to 30B-A3B, refinement density decreases, while the numbers of SCCs and inter-component edges increase. For example, on GSM-Hard with Qwen3-8B, refinement density decreases from 0.66 to 0.24 and the average SCC count increases from 2.22 to 4.42, alongside an accuracy improvement from 72.30\% to 79.24\%. \textbf{Higher accuracy with fewer judged refinement edges suggests that effective collaboration depends on selectively identifying and organizing useful refinement relations.} The resulting topology separates agents into more mutually reachable groups and connects these groups through additional component-level links. These findings support our central premise: imperfect reasoning states can contain exploitable complementary information, and refinement assessment plays a key role in organizing this information into effective collaboration.

\begin{figure}[htbp]
    \centering
    \vspace{-2pt}
    \includegraphics[width=0.7\linewidth]{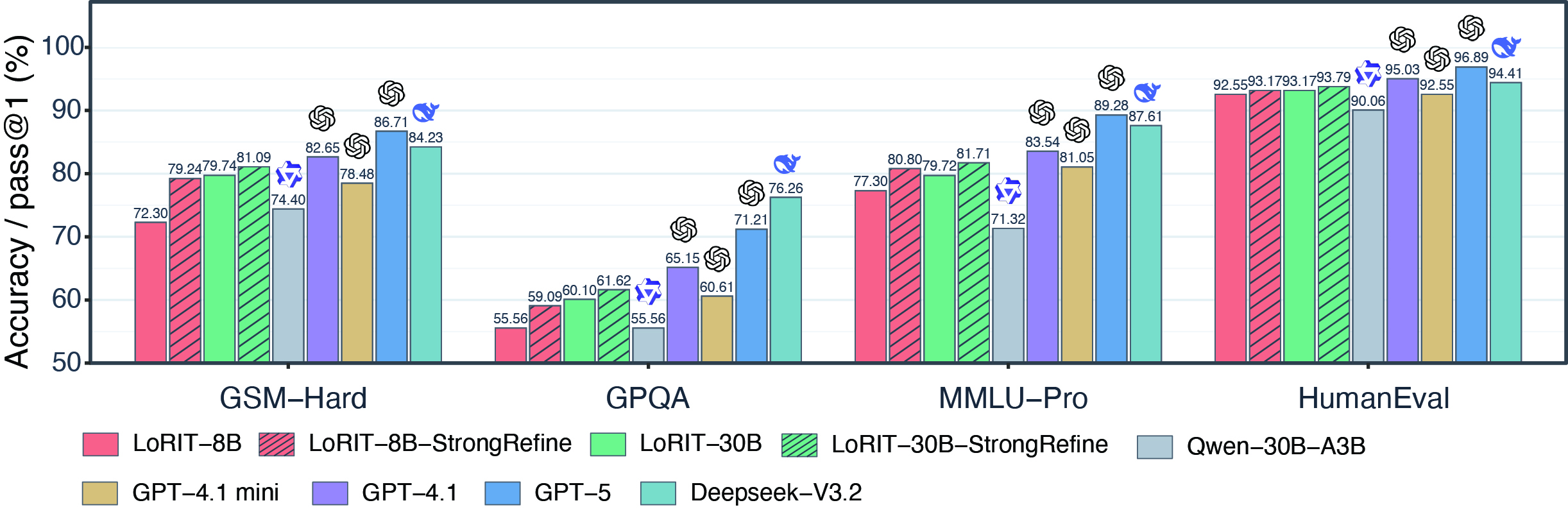}
    \vspace{-10pt}
    \caption{Comparison of \textsc{LoRIT} with single-agent
    model baselines across four benchmarks.
    Solid and hatched \textsc{LoRIT} bars use the reasoning backbone
    and GPT-5-mini as the refinement judge respectively.
    The 30B setting refers to Qwen3-30B-A3B.}
    \label{fig:strong_model_comparison}
    \vspace{-10pt}
\end{figure}
\paragraph{Comparison with Frontier Models.} We further compare \textsc{LoRIT} with larger and proprietary single-agent models in Figure~\ref{fig:strong_model_comparison}. Using Qwen3-8B reasoning agents and GPT-5-mini as the refinement judge, \textsc{LoRIT}-8B-StrongRefine outperforms single-agent Qwen3-30B-A3B on all four benchmarks, including \textbf{gains of 4.84 percentage points} on GSM-Hard and \textbf{9.48 points} on MMLU-Pro, and reaches the same performance level as GPT-4.1 mini. These results indicate that better identification of recipient-specific refinements helps smaller reasoning agents collaborate more efficiently. With improved collaboration, \textsc{LoRIT} can potentially boost smaller models to the performance of stronger individual models.

\vspace{-5pt}
\section{Further Analysis on \textsc{LoRIT}}
\vspace{-3pt}

\begingroup

\subsection{Refinement Dynamics and Consensus}
\label{sec:refinement_dynamics}
\vspace{-3pt}

To understand how \textsc{LoRIT} turns imperfect individual reasoning into stronger collective solutions, we first examine how collective answers evolve during refinement and how corrected states are retained through final readout. We analyze eight-agent \textsc{LoRIT} runs with Qwen3-1.7B, 8B, and 30B-A3B on GSM-Hard and GPQA, using the reasoning backbone as the refinement judge.

\vspace{-10pt}
\begin{table}[htbp]
\centering
\caption{
Answer diversity and consensus across refinement rounds.
Each entry reports values at $t=0/1/2$.
Distinct answers is the mean number of distinct normalized
answers among all eight agents; Agreement is the mean
fraction sharing the most frequent answer.
Wrong unanimity is the percentage of problems on which
all eight agents give the same incorrect answer.
For early-stopped problems, the last states are carried forward.
}
\label{tab:round_consensus}
\vspace{3pt}

\fontsize{6}{6}\selectfont
\renewcommand{\arraystretch}{1.1}
\setlength{\tabcolsep}{6pt}
\setlength{\aboverulesep}{0pt}
\setlength{\belowrulesep}{0pt}

\resizebox{\linewidth}{!}{
\begin{tabular}{llccc}
\toprule
Backbone & Dataset
& \cellcolor{gray!20}\shortstack{Distinct answers\\$t=0/1/2$}
& \cellcolor{gray!20}\shortstack{Agreement (\%)\\$t=0/1/2$}
& \cellcolor{gray!20}\shortstack{Wrong unanimity (\%)\\$t=0/1/2$} \\
\midrule

Qwen3-1.7B & GSM-Hard
& 2.91 / 1.92 / 1.63
& 60.0 / 78.9 / 85.2
& 17.5 / 10.5 / 2.7 \\

Qwen3-8B & GSM-Hard
& 2.10 / 1.32 / 1.25
& 76.7 / 92.5 / 96.1
& 23.1 / 17.0 / 5.2 \\

Qwen3-30B-A3B & GSM-Hard
& 1.58 / 1.28 / 1.13
& 86.9 / 93.4 / 96.9
& 21.6 / 16.3 / 9.6 \\

\midrule

Qwen3-1.7B & GPQA
& 2.39 / 1.79 / 1.73
& 66.2 / 79.4 / 81.6
& 29.3 / 25.8 / 8.1 \\

Qwen3-8B & GPQA
& 2.11 / 1.52 / 1.32
& 73.4 / 86.4 / 93.8
& 33.8 / 23.2 / 10.1 \\

Qwen3-30B-A3B & GPQA
& 1.83 / 1.40 / 1.25
& 78.5 / 80.5 / 95.3
& 30.8 / 19.2 / 10.1 \\

\bottomrule
\end{tabular}
}
\vspace{-2pt}
\end{table}

Table~\ref{tab:round_consensus} shows that \textbf{answer agreement increases while incorrect unanimity decreases in all six settings}. Agreement rises from 60.0--86.9\% at initialization to 81.6--96.9\% after refinement, while wrong unanimity decreases by 12.0--23.7 percentage points. Meanwhile, \textbf{some answer-level diversity remains}: the final mean number of distinct answers ranges from 1.13 to 1.73, indicating that different answers persist on some problems.

We further examine peer-information receipt and correctness
changes among final readout candidates, with detailed
statistics reported in Appendix~\ref{app:refinement_dynamics}.
The following case connects these aggregate results
with a concrete reasoning revision.

\begin{loritcase}
\textbf{Setting and task.}
Eight Qwen3-8B agents, with Qwen3-8B as the refinement
judge, solve a GSM-Hard problem:
a price of $1{,}604{,}814$ increases annually by
$5\%$ of its \emph{original value}.
Find the price after three years, rounded to the
nearest integer.

\medskip
\textcolor{loritcaseblue}{
\textbf{1. Useful observations in imperfect states.}}
Sources $A_0$ and $A_3$ use compound growth but also
question that assumption.
In particular, $A_3$ notes that the wording implies
a simple annual increase.

\medskip
\textcolor{loritcaseblue}{
\textbf{2. Recipient correction and final readout.}}
After receiving these states, recipients $A_4$ and $A_5$
replace compounding with a fixed annual increase:
\[
P_3=1{,}604{,}814(1+3\times0.05)
   =1{,}845{,}536.1
   \longrightarrow \boxed{1{,}845{,}536}.
\]
Both retain this answer after the second update.
The final source SCC contains all eight agents,
including both corrected recipients, and final
synthesis returns the correct answer.

\medskip
\textcolor{loritcaseblue}{
\textbf{3. Replay evidence.}}
One-step replays restart from the same saved recipient
states. Self-revision uses no peer inputs;
the other conditions use the logged peers or remove
$A_0$ and $A_3$ from that set.

\begin{center}
\renewcommand{\arraystretch}{1.08}
\setlength{\tabcolsep}{6pt}
\begin{tabular}{lccc}
\toprule
Recipient & Self-revision & Logged peers
& \shortstack{Peers without\\$A_0,A_3$} \\
\midrule
$A_4$ & $0/40$ & \textbf{$24/40$} & $0/32$ \\
$A_5$ & $0/40$ & \textbf{$8/40$}  & $0/32$ \\
\bottomrule
\end{tabular}
\end{center}

\textit{Entries are correct outputs / independent fresh
samples, excluding the original logged update.}
\end{loritcase}

\subsection{Additional Experiments and Ablations}
\label{sec:additional_analyses}
\vspace{-3pt}

Appendix~\ref{app:additional_results} validates refinement judgments and evaluates heterogeneous agent teams, tool and memory augmentation, accuracy--cost trade-offs across backbone scales, and multi-agent debate baselines.
Appendix~\ref{app:ablations} further examines agent count and role composition, independent synthesis and budget-matched Self-Consistency, transitive reduction, cross-SCC broadcast, dynamic topology re-induction, update limits, and source-component readout, clarifying their effects on collective performance and inference cost.

\par
\endgroup

\vspace{-5pt}
\section{Related Work}
\vspace{-5pt}
\label{sec:related_work}
\vspace{-1pt}
\paragraph{Collaborative Reasoning with LLM Agents.}
LLM-based multi-agent systems combine specialized roles and iterative interaction for complex tasks. AutoGen~\citep{wu2023autogen} and ChatDev~\citep{qian2024chatdev} support structured agent collaboration, while multi-agent debate~\citep{du2023improving} and ChatEval~\citep{chan2024chateval} use dialogue for reasoning and evaluation. DMAD~\citep{liu2025breaking} and
CONSENSAGENT~\citep{pitre2025consensagent} address homogeneous reasoning and sycophantic agreement, respectively. Self-Consistency~\citep{wang2022self} aggregates independently sampled reasoning paths without inter-agent communication. \textsc{LoRIT} determines communication through recipient-specific
refinement relations among agents' evolving reasoning states.

\vspace{-7pt}
\paragraph{Communication Topology Design.} Communication topology shapes the performance and efficiency of multi-agent systems. MacNet~\citep{qian2025scaling} studies collaboration across network scales and DAG topologies with local actor--critic refinement. GPTSwarm~\citep{zhuge2024language} optimizes node prompts and inter-agent connections, while G-Designer~\citep{zhang2024g} learns query-conditioned topologies through a variational graph autoencoder. AgentPrune~\citep{zhang2025cut} prunes spatial and temporal connections, whereas AgentDropout~\citep{wang2025agentdropout} removes low-contribution agents and refines the remaining communication structure. TopoDIM~\citep{sun2026topodim} generates topologies supporting conditioned, feedback, and debate interactions. These methods organize communication through structural design, learned generation, or pruning.

\vspace{-7pt}
\paragraph{State-Dependent Multi-Agent Organization.}
Adaptive coordination uses information generated during execution to organize agents. DyLAN~\citep{liu2023dynamic} selects active agents based on intermediate responses and uses importance estimates for team selection. AgentNet~\citep{yang2026agentnet} combines task routing with experience-driven adaptation of agent capabilities and connectivity. SelfOrg~\citep{tastan2026stochastic} rebuilds response-dependent DAGs using semantic similarity and contribution estimates. \textsc{LoRIT} instead assesses whether one reasoning state can concretely improve a particular recipient. These directional relations capture mutual and cyclic refinements without requiring either agent to be better overall. Reassessing them after reasoning updates allows communication to track evolving opportunities for refinement.

\vspace{-5pt}
\section{Conclusion}
\vspace{-5pt}
We presented \textsc{LoRIT}, a training-free framework that induces communication topology from directional, recipient-specific reasoning refinements. By reassessing how agents can improve one another as their reasoning evolves, \textsc{LoRIT} accommodates mutual refinement and couples communication with reasoning updates. Our theoretical analysis establishes component-level minimality and agent-level reachability preservation, while experiments across reasoning and coding benchmarks demonstrate broad improvements across backbone scales. Stronger refinement assessment further enables groups of smaller models to approach or surpass larger single-agent baselines. These findings highlight that effective collaboration depends on identifying and organizing useful complementary information within imperfect reasoning states.

\section{AI Use Statement}
We used GPT-6 to polish the manuscript and assist in refining mathematical formulations. The core code framework was implemented by the authors. Claude Code assisted with code execution, testing, and server management.

\section{Reproducibility statement}
Appendix~\ref{app:implementation} describes the implementation of
\textsc{LoRIT}. Appendix~\ref{app:baseline} details the baseline configurations
and evaluation protocols. The cited benchmark papers provide access to
the datasets. The source code is available at \url{https://github.com/yuqcheng/LoRIT}.

\newpage

\appendix
\section{Theoretical Properties of \textsc{LoRIT}}
\label{app:proofs}

This section provides formal statements and proofs for the structural
properties used in Section~\ref{sec:topology}. We first establish the
order-theoretic structure induced by local refinement relations, and then show
that the component-level topology and its agent-level expansion preserve the
corresponding refinement reachability.

\subsection{Refinement Preorder and Quotient Order}

Recall that
$\mathcal{D}^{(t)}=(\mathcal{V},\mathcal{E}_{\mathrm{ref}}^{(t)})$
is the direct refinement graph at collaboration round $t$. We define
\[
    i\preceq_t j
    \quad\Longleftrightarrow\quad
    i=j
    \;\text{ or }\;
    i\leadsto j
    \text{ in }\mathcal{D}^{(t)}.
\]

\paragraph{Proposition 1 (Refinement Reachability Preorder).}
\emph{The relation $\preceq_t$ is a preorder over $\mathcal{V}$.}

\begin{proof}
Reflexivity follows directly from the definition since
$i\preceq_t i$ for every $i\in\mathcal{V}$.

For transitivity, suppose $i\preceq_t j$ and $j\preceq_t k$.
The cases involving equality are immediate. Otherwise, there exists a
directed path from $i$ to $j$ and a directed path from $j$ to $k$ in
$\mathcal{D}^{(t)}$. Concatenating these paths gives a directed path from
$i$ to $k$, and hence $i\preceq_t k$.

Therefore, $\preceq_t$ is reflexive and transitive and is thus a preorder.
\end{proof}

We next define
\[
    i\sim_t j
    \quad\Longleftrightarrow\quad
    i\preceq_t j
    \;\land\;
    j\preceq_t i.
\]

\paragraph{Lemma 1 (Mutual Reachability Equivalence).}
\emph{The relation $\sim_t$ is an equivalence relation over
$\mathcal{V}$, and its equivalence classes are exactly the strongly connected
components of $\mathcal{D}^{(t)}$.}

\begin{proof}
Reflexivity follows from $i\preceq_t i$. Symmetry follows immediately from
the definition. For transitivity, suppose $i\sim_t j$ and $j\sim_t k$.
Then
\[
    i\preceq_t j\preceq_t k
    \qquad\text{and}\qquad
    k\preceq_t j\preceq_t i.
\]
By transitivity of $\preceq_t$, we obtain
$i\preceq_t k$ and $k\preceq_t i$, hence $i\sim_t k$.

Two vertices belong to the same strongly connected component precisely when
each is reachable from the other. Therefore, the equivalence classes induced
by $\sim_t$ coincide exactly with the SCCs of
$\mathcal{D}^{(t)}$.
\end{proof}

Let $\mathcal{V}/{\sim_t}$ denote the quotient set and define
\[
    [i]_t\preceq_t^q[j]_t
    \quad\Longleftrightarrow\quad
    i\preceq_t j.
\]

\paragraph{Proposition 2 (Refinement Quotient Order).}
\emph{The relation $\preceq_t^q$ is well-defined and forms a partial order
over $\mathcal{V}/{\sim_t}$. Its graph representation is the reachability
order induced by the condensation DAG
$\mathcal{C}^{(t)}
=\operatorname{Condensation}(\mathcal{D}^{(t)})$.}

\begin{proof}
We first show that $\preceq_t^q$ is well-defined. Suppose
$i\sim_t i'$ and $j\sim_t j'$. If $i\preceq_t j$, then
\[
    i'\preceq_t i\preceq_t j\preceq_t j',
\]
and transitivity gives $i'\preceq_t j'$. Hence the relation does not depend
on the choice of representatives.

Reflexivity and transitivity follow directly from those of $\preceq_t$.
For antisymmetry, suppose
\[
    [i]_t\preceq_t^q[j]_t
    \qquad\text{and}\qquad
    [j]_t\preceq_t^q[i]_t.
\]
Then $i\preceq_t j$ and $j\preceq_t i$, so $i\sim_t j$ and therefore
$[i]_t=[j]_t$.

Thus, $\preceq_t^q$ is a partial order. By Lemma~1, its elements are exactly
the SCCs of $\mathcal{D}^{(t)}$. Contracting each SCC into a single vertex
produces the condensation DAG $\mathcal{C}^{(t)}$, whose reachability relation
is precisely $\preceq_t^q$.
\end{proof}

\subsection{Minimal Component-Level Topology}

Recall that $\mathcal{G}^{(t)}$ is defined as
\[
    \mathcal{G}^{(t)}
    =
    \operatorname{Hasse}
    (\mathcal{V}/{\sim_t},\preceq_t^q)
    =
    \operatorname{TR}(\mathcal{C}^{(t)}).
\]

\paragraph{Theorem 1 (Minimal Refinement-Preserving Topology).}
\emph{For the fixed quotient node set $\mathcal{V}/{\sim_t}$,
$\mathcal{G}^{(t)}$ is the unique minimum-edge directed graph preserving the
reachability relation of $\mathcal{C}^{(t)}$. In particular,}
\[
    \operatorname{Reach}(\mathcal{G}^{(t)})
    =
    \operatorname{Reach}(\mathcal{C}^{(t)}).
\]

\begin{proof}
By Proposition~2, $\mathcal{C}^{(t)}$ is a directed acyclic graph representing
the quotient partial order. The Hasse diagram of a finite partial order
contains exactly its cover relations. Equivalently, for a finite DAG, these
edges constitute its transitive reduction.

Removing an edge implied by a longer directed path does not change
reachability. Repeatedly removing all such transitively redundant edges
therefore yields $\mathcal{G}^{(t)}$ with
\[
    \operatorname{Reach}(\mathcal{G}^{(t)})
    =
    \operatorname{Reach}(\mathcal{C}^{(t)}).
\]

Conversely, consider any cover relation $C_a\lessdot_t C_b$. By definition,
there exists no component $C$ satisfying
\[
    C_a\prec_t^q C\prec_t^q C_b.
\]
Therefore, if the edge $C_a\rightarrow C_b$ were removed, there could be no
alternative directed path from $C_a$ to $C_b$ without introducing an
intermediate component, contradicting the cover relation. Hence every
reachability-preserving graph on the same quotient node set must contain all
cover edges.

It follows that the Hasse diagram contains the minimum possible number of
edges among all graphs preserving the quotient reachability relation. Since
the transitive reduction of a finite DAG is unique
\citep{aho1972transitive}, $\mathcal{G}^{(t)}$ is unique.
\end{proof}

\paragraph{Remark.}
Theorem~1 establishes structural minimality only. It does not imply that
removing a transitive edge preserves the exact reasoning content received by
an agent in a single collaboration round, nor does it imply minimum token
cost after the component topology is expanded to individual agents.

\subsection{Agent-Level Reachability Preservation}

The component topology $\mathcal{G}^{(t)}$ is expanded into the execution
graph $\mathcal{H}^{(t)}$ according to
\[
\begin{aligned}
    \mathcal{E}_{\mathcal H}^{(t)}
    ={}&
    \left\{
        (i,j)\in\mathcal{E}_{\mathrm{ref}}^{(t)}
        :
        q_t(i)=q_t(j)
    \right\}
    \\
    &\cup
    \left\{
        (i,j):
        (q_t(i),q_t(j))
        \in\mathcal{E}(\mathcal{G}^{(t)})
    \right\}.
\end{aligned}
\]

\paragraph{Proposition 3 (Agent-Level Reachability Preservation).}
\emph{For every collaboration round $t$,}
\[
    \operatorname{Reach}(\mathcal{H}^{(t)})
    =
    \operatorname{Reach}(\mathcal{D}^{(t)}).
\]

\begin{proof}
We prove both inclusions.

\textbf{($\subseteq$)}
Consider any edge $(i,j)\in\mathcal{E}_{\mathcal H}^{(t)}$.

If $q_t(i)=q_t(j)$, then by construction
$(i,j)\in\mathcal{E}_{\mathrm{ref}}^{(t)}$, so
$i\leadsto j$ in $\mathcal{D}^{(t)}$.

Otherwise,
\[
    (q_t(i),q_t(j))\in\mathcal{E}(\mathcal{G}^{(t)}).
\]
Let $C_a=q_t(i)$ and $C_b=q_t(j)$. Since $C_a\rightarrow C_b$ is a
Hasse edge, $C_a\prec_t^q C_b$. Hence there exist
$u\in C_a$ and $v\in C_b$ such that
\[
    u\leadsto v
    \quad\text{in }\mathcal{D}^{(t)}.
\]
Because $C_a$ and $C_b$ are SCCs,
\[
    i\leadsto u
    \qquad\text{and}\qquad
    v\leadsto j.
\]
Therefore,
\[
    i\leadsto u\leadsto v\leadsto j
\]
in $\mathcal{D}^{(t)}$.

Thus every edge of $\mathcal{H}^{(t)}$ connects a pair already related by
reachability in $\mathcal{D}^{(t)}$. Concatenating this argument along any
path in $\mathcal{H}^{(t)}$ gives
\[
    \operatorname{Reach}(\mathcal{H}^{(t)})
    \subseteq
    \operatorname{Reach}(\mathcal{D}^{(t)}).
\]

\textbf{($\supseteq$)}
Suppose $i\leadsto j$ in $\mathcal{D}^{(t)}$.

If $q_t(i)=q_t(j)$, then $i$ and $j$ lie in the same SCC. The execution graph
retains every original refinement edge whose endpoints lie in the same SCC.
Therefore, the original path from $i$ to $j$ restricted to that SCC is also
present in $\mathcal{H}^{(t)}$.

Now suppose $q_t(i)\neq q_t(j)$. Since $i\leadsto j$ in
$\mathcal{D}^{(t)}$,
\[
    q_t(i)\preceq_t^q q_t(j).
\]
By Theorem~1, $\mathcal{G}^{(t)}$ preserves the reachability of the
condensation DAG. Hence there exists a Hasse path
\[
    C_0
    \rightarrow
    C_1
    \rightarrow
    \cdots
    \rightarrow
    C_m,
\]
where $C_0=q_t(i)$ and $C_m=q_t(j)$.

For every Hasse edge $C_\ell\rightarrow C_{\ell+1}$, the all-to-all expansion
places an execution edge between every member of $C_\ell$ and every member of
$C_{\ell+1}$. We may therefore choose a path beginning at $i$, traversing the
components $C_0,\ldots,C_m$, and ending directly at $j$. Hence
$i\leadsto j$ in $\mathcal{H}^{(t)}$.

Therefore,
\[
    \operatorname{Reach}(\mathcal{D}^{(t)})
    \subseteq
    \operatorname{Reach}(\mathcal{H}^{(t)}).
\]

Combining the two inclusions proves
\[
    \operatorname{Reach}(\mathcal{H}^{(t)})
    =
    \operatorname{Reach}(\mathcal{D}^{(t)}).
\]
\end{proof}

\paragraph{Remark.}
Proposition~3 is a static structural statement for a fixed collaboration
round. It does not guarantee that reasoning content is preserved along a
multi-round path. Such propagation depends on the LLM revision operator and
on the topology re-induced from subsequent reasoning states.

\section{Implementation of \textsc{LoRIT}}
\label{app:implementation}

\subsection{Agent Initialization and Inference Settings}

By default, each run uses eight agents, one for each role in the
ordered agent pool \{General Assistant, Mathematician, Economist,
Psychologist, Programmer, Lawyer and Historian, Biologist,
Physicist and Chemist\}.
For experiments with $N>8$, we instantiate $N$ agents by cycling
through this pool in the listed order.
Every agent independently solves the same query under its
role-specific system prompt, producing an initial answer and
reasoning trace at $t=0$. The role prompts provide different domain
perspectives, while communication partners are determined from
subsequent refinement assessments.

The reasoning agents, refinement assessor, and final readout share
the same backbone LLM within each experiment. Unless otherwise
specified, the maximum generation length is 8,192 tokens and the
sampling temperature is 0.5. The eight role prompts are as follows:

\begin{description}
    \raggedright
    \item[General Assistant.]
    \texttt{You are a general assistant. You integrate knowledge
    across domains, break down complex problems, and provide
    clear reasoning while checking assumptions.}

    \item[Mathematician.]
    \texttt{You are a mathematician. You use mathematical logic,
    derive solutions step by step, and verify calculations,
    boundary cases, and counterexamples.}

    \item[Economist.]
    \texttt{You are an economist. You analyze incentives,
    constraints, and trade-offs using economics, finance,
    and decision theory, carefully examining causal assumptions.}

    \item[Psychologist.]
    \texttt{You are a psychologist. You analyze cognition,
    behavior, and social interactions, considering biases,
    contextual factors, and alternative explanations.}

    \item[Programmer.]
    \texttt{You are a programmer. You design algorithms, debug
    implementations, and check correctness, efficiency, and
    edge cases against task requirements.}

    \item[Lawyer and Historian.]
    \texttt{You are a lawyer and historian. You evaluate claims
    using legal principles, historical context, and evidence,
    distinguishing facts from interpretations.}

    \item[Biologist.]
    \texttt{You are a biologist. You apply biology, genetics,
    physiology, and ecology to explain biological mechanisms
    and critically evaluate experimental evidence.}

    \item[Physicist and Chemist.]
    \texttt{You are a physicist and chemist. You combine physical
    laws and chemical principles to analyze matter, energy,
    and reactions, checking units, conservation laws,
    and assumptions.}
\end{description}

\subsection{Pairwise Refinement Judgments}

At each topology induction, \textsc{LoRIT} evaluates every ordered pair of
distinct agents. The backbone LLM uses the following instruction:

\begin{quote}
\small\ttfamily\raggedright
For the same problem, does SOURCE provide actionable reasoning to fix a specific weakness in TARGET? Agreement, answer differences, verbosity, confidence, or repetition alone do not qualify. Judge SOURCE$\rightarrow$TARGET independently; both directions may hold.
\end{quote}

The verdict determines the binary relation $R_t(i,j)$.

\subsection{Overall Algorithm}

Algorithm~\ref{alg:lorit} summarizes the complete procedure.
The refinement judge $J$ uses the reasoning backbone by default
and GPT-5-mini in the stronger-judge experiments.
We perform at most $T=2$ reasoning updates after independent
initialization. Each update reads from the same state snapshot,
after which the communication topology is reconstructed.
Early stopping is triggered when the execution-graph edge set
remains unchanged between consecutive rounds.
Final aggregation uses the source components of the most
recently induced topology.

\begin{algorithm}[t]
\caption{\textsc{LoRIT}: Local Refinement-Induced Topology}
\label{alg:lorit}
\small
\begin{algorithmic}[1]
\Require Query $Q$; role-conditioned agents
         $\{A_i\}_{i=1}^{N}$; refinement judge $J$;
         maximum update rounds $T$
\Ensure Final answer $\hat a$

\For{$i=1,\ldots,N$}
    \State $S_i \gets \Call{Solve}{A_i,Q}$
    \Comment{Independent initialization}
\EndFor
\State $\mathcal{S}\gets(S_1,\ldots,S_N)$; $t\gets 0$
\State $(\mathcal{G},\mathcal{H})
       \gets \Call{InduceTopology}{Q,\mathcal{S},J}$

\While{$t<T$}
    \For{$i=1,\ldots,N$}
        \Comment{Synchronous updates from $\mathcal{S}$}
        \State $S_i^{+}\gets
        \Call{Refine}{A_i,Q,S_i,
        \{S_j:(j,i)\in E(\mathcal{H})\}}$
    \EndFor
    \State $\mathcal{S}^{+}\gets(S_1^{+},\ldots,S_N^{+})$
    \State $(\mathcal{G}^{+},\mathcal{H}^{+})
           \gets \Call{InduceTopology}{Q,\mathcal{S}^{+},J}$
    \State $\mathrm{stable}\gets
           [E(\mathcal{H}^{+})=E(\mathcal{H})]$
    \State $(\mathcal{S},\mathcal{G},\mathcal{H})
           \gets(\mathcal{S}^{+},\mathcal{G}^{+},\mathcal{H}^{+})$
    \State $t\gets t+1$
    \If{$\mathrm{stable}$}
        \State \textbf{break}
        \Comment{Structural early stopping}
    \EndIf
\EndWhile

\State $\mathcal{M}\gets
       \{C\in V(\mathcal{G}):\deg_{\mathcal{G}}^{-}(C)=0\}$
       \Comment{Source components}
\State $\mathcal{I}_{*}\gets\bigcup_{C\in\mathcal{M}}C$
\If{$|\mathcal{I}_{*}|=1$}
    \State $k\gets$ the unique element of $\mathcal{I}_{*}$
    \State \Return $\Call{Answer}{S_k}$
\EndIf
\State \Return $\rho(Q,\{S_i:i\in\mathcal{I}_{*}\})$
       \Comment{Backbone-based readout}

\Statex
\Function{InduceTopology}{$Q,\mathcal{S},J$}
    \State $\mathcal{V}\gets\{1,\ldots,N\}$
    \ForAll{$(i,j)\in\mathcal{V}\times\mathcal{V}$ with $i\ne j$}
        \State $R(i,j)\gets J(Q,S_i,S_j)$
        \Comment{SOURCE $i$ refines TARGET $j$}
    \EndFor
    \State $\mathcal{D}\gets
           (\mathcal{V},\{(i,j):i\ne j,\ R(i,j)=1\})$
    \State $\mathcal{P}\gets\operatorname{SCC}(\mathcal{D})$
    \State $\mathcal{G}\gets
           \operatorname{TR}
           (\operatorname{Condensation}(\mathcal{D}))$
    \State $E_{\mathcal{H}}\gets
           \{(i,j)\in E(\mathcal{D}):
           \exists C\in\mathcal{P},\ i,j\in C\}$
           \Comment{Retain intra-SCC edges}
    \ForAll{$(C_a,C_b)\in E(\mathcal{G})$}
        \State $E_{\mathcal{H}}\gets
               E_{\mathcal{H}}\cup(C_a\times C_b)$
               \Comment{Expand component links}
    \EndFor
    \State $\mathcal{H}\gets(\mathcal{V},E_{\mathcal{H}})$
    \State \Return $(\mathcal{G},\mathcal{H})$
\EndFunction
\end{algorithmic}
\end{algorithm}

\section{Baseline Configurations and Evaluation Protocols}
\label{app:baseline}

\subsection{Baselines}

We compare \textsc{LoRIT} with the following single-agent reasoning and multi-agent communication baselines:
\begin{itemize}
    \item \textbf{Single Agent} generates a response through
    a single independent execution without peer interaction
    or aggregation, using the \textit{General Assistant}
    system prompt from our agent pool.

    \item \textbf{Chain-of-Thought (CoT)}~\citep{wei2022chain}
    prompts a single agent to produce intermediate reasoning
    steps before giving its final answer.
    We use the same \textit{General Assistant} system prompt
    with an additional instruction for step-by-step reasoning.

    \item \textbf{Self-Consistency}~\citep{wang2022self}
    independently samples multiple reasoning paths and
    aggregates their answers without inter-agent communication.
    We use the General Assistant system
    prompt, sample 50 independent reasoning trajectories per problem
    at temperature $0.5$ with a maximum generation length of 8,192
    tokens, and select the most frequent extracted answer.
    Appendix~\ref{app:communication_controls} additionally reports
    a comparison with budget-matched independent sampling.

    \item {\textbf{Debate-Du}~\citep{du2023improving}
    enables agents to revise their answers through repeated exchanges
    of reasoning. We evaluate three agents with two debate cycles
    and an eight-agent configuration with the same two-cycle limit
    (Appendix~\ref{app:debate_comparison}).}

    \item {\textbf{MAD}~\citep{liang2024encouraging}
    encourages divergent thinking through debate between agents.
    We use its official implementation\footnote{\url{https://github.com/Skytliang/Multi-Agents-Debate}}
    with its default debate configuration and native role prompts
    (Appendix~\ref{app:debate_comparison}).}

    \item \textbf{Full-Mesh} uses a fully connected communication
    structure in which each agent receives responses from all
    other agents.
    We use the same ordered agent pool and role-specific
    system prompts as \textsc{LoRIT}.

    \item \textbf{DyLAN}~\citep{liu2023dynamic}
    dynamically selects active agents based on intermediate
    responses and uses agent importance estimates for team
    selection.
    We use its official implementation\footnote{
    \url{https://github.com/SALT-NLP/DyLAN}}
    with default method-specific hyperparameters,
    adopting the same agent role pool and system prompts
    as \textsc{LoRIT}.

    \item \textbf{MacNet}~\citep{qian2025scaling}
    organizes collaboration over directed acyclic graphs
    with local actor--critic refinement.
    We use its official implementation\footnote{
    \url{https://github.com/OpenBMB/ChatDev/tree/macnet}}
    with default method-specific hyperparameters,
    adopting the same agent role pool and system prompts
    as \textsc{LoRIT} while retaining its actor--critic
    interaction mechanism.

    \item \textbf{G-Designer}~\citep{zhang2024g}
    learns query-conditioned communication topologies
    through a variational graph autoencoder.
    We use its official implementation\footnote{
    \url{https://github.com/yanweiyue/GDesigner}}
    with default method-specific hyperparameters
    and the same agent role pool and system prompts
    as \textsc{LoRIT}.

    \item \textbf{TopoDIM}~\citep{sun2026topodim}
    generates task-conditioned communication topologies
    supporting conditioned, feedback, and debate interactions.
    We use its official implementation\footnote{
    \url{https://github.com/Sundiasy/TopoDIM}}
    with default method-specific hyperparameters,
    adopting the same agent role pool and system prompts
    as \textsc{LoRIT} while preserving its interaction modes.

    \item \textbf{SelfOrg}~\citep{tastan2026stochastic}
    constructs and updates response-dependent DAGs using
    semantic similarity and agent contribution estimates.
    We use its official implementation\footnote{
    \url{https://github.com/tnurbek/selforg}}
    with default method-specific hyperparameters
    and the same agent role pool and system prompts
    as \textsc{LoRIT}.
\end{itemize}

\paragraph{API-based model baselines.}
We additionally evaluate GPT-4.1, GPT-4.1 mini, GPT-5, and DeepSeek-V3.2 through their respective APIs. These single-agent baselines use the \textit{General Assistant} system prompt, the first role in our agent pool. GPT-5-mini is also accessed through its API when serving as the stronger refinement judge, using the pairwise refinement prompt in Appendix~\ref{app:implementation}.

\paragraph{Hardware and inference backend.}
Our local computing resources consist of one NVIDIA H200 GPU and four NVIDIA A40 GPUs, with CUDA 12.8. All locally deployed open-weight LLMs are served using vLLM.

\subsection{Evaluation Protocols}

\paragraph{Mathematics, science, and general knowledge.}
Following the direct-scoring protocol in MASLab~\citep{ye2025maslab}, we use
xVerify~\citep{chen2025xverify}, a fine-tuned answer verifier, to assess the correctness of generated answers against ground-truth references. As an additional consistency check, we use dataset-specific rules to extract final answers and compare them with the ground truth. Across these benchmarks, the dataset-level accuracies obtained by the two evaluation procedures differ by no more than five percentage points. We report xVerify-based accuracy in the result tables.

\paragraph{HumanEval.}
We follow the official execution-based evaluation protocol of HumanEval~\citep{chen2021evaluating}. Generated programs are evaluated against the provided test suites, and we report pass@1 as the measure of functional correctness.

\paragraph{MAB-Coding.}
For the coding scenario of MultiAgentBench~\citep{zhu2025multiagentbench}, we follow the benchmark's original evaluation rubric, covering instruction following, executability, consistency, and code quality. We instantiate the external LLM evaluator with GPT-5-mini via API and report the resulting benchmark score.

\section{Additional Results}
\label{app:additional_results}

\subsection{Validation of Refinement Judgments}
\label{app:refinement_validation}

We evaluate whether refinement judgments identify
recipient-specific corrective information and whether
the accepted relations support useful reasoning updates.
For each of GSM-Hard and GPQA, both judges evaluate
the same 200 saved Qwen3-8B state pairs against
independently annotated and adjudicated human labels.
We additionally examine judgment consistency,
sensitivity to input presentation, and downstream
utility through paired one-step updates.

\begin{table}[htbp]
\centering
\vspace{-10pt}
\caption{
Validation of directional refinement judgments.
Semantic validation uses the same 200 state pairs
and adjudicated human labels for both judges within
each dataset. Human inter-annotator $\kappa$ measures
agreement before adjudication.
NPV denotes negative predictive value.
Repeated agreement measures verdict consistency
across three evaluations under the deployed decoding
settings. Flip rates assess sensitivity to presentation
order or non-informative padding while preserving
source--target direction and reasoning content.
Update gains are measured relative to self-revision
from the same target states, in percentage points.
}
\label{tab:refinement_validation}
\vspace{4pt}

\renewcommand{\arraystretch}{1.12}
\setlength{\tabcolsep}{5pt}
\setlength{\aboverulesep}{0pt}
\setlength{\belowrulesep}{0pt}

\resizebox{\textwidth}{!}{
\begin{tabular}{lcccc}
\toprule

& \multicolumn{2}{c}{
    \cellcolor{gray!20}\textbf{GSM-Hard}}
& \multicolumn{2}{c}{
    \cellcolor{gray!20}\textbf{GPQA}} \\

\cmidrule{2-3}
\cmidrule{4-5}

Metric
& Qwen3-8B & GPT-5-mini
& Qwen3-8B & GPT-5-mini \\
\midrule

\rowcolor{gray!10}
\multicolumn{5}{l}{
    \textit{Semantic validity against human annotations}} \\

Audited directed pairs
& \multicolumn{2}{c}{200}
& \multicolumn{2}{c}{200} \\

Human-positive / human-negative pairs
& \multicolumn{2}{c}{104 / 96}
& \multicolumn{2}{c}{90 / 110} \\

Human inter-annotator $\kappa$
& \multicolumn{2}{c}{0.812}
& \multicolumn{2}{c}{0.735} \\

Precision (\%) $\uparrow$
& 85.71 & 95.24 & 84.34 & 89.47 \\

Recall (\%) $\uparrow$
& 92.31 & 96.15 & 77.78 & 94.44 \\

F1 (\%) $\uparrow$
& 88.89 & 95.69 & 80.92 & 91.89 \\

Judge--human $\kappa$ $\uparrow$
& 0.759 & 0.910 & 0.664 & 0.849 \\

NPV (\%) $\uparrow$
& 90.91 & 95.79 & 82.91 & 95.24 \\

\midrule
\rowcolor{gray!10}
\multicolumn{5}{l}{
    \textit{Consistency and sensitivity}} \\

Repeated verdict agreement (\%) $\uparrow$
& 90.4 & 88.8 & 99.4 & 98.7 \\

Presentation-order flip rate (\%) $\downarrow$
& 12.1 & 10.6 & 3.1 & 3.5 \\

Non-informative padding flip rate (\%) $\downarrow$
& 5.6 & 7.2 & 2.5 & 8.3 \\

\midrule
\rowcolor{gray!10}
\multicolumn{5}{l}{
    \textit{Utility in paired one-step updates}} \\

Update gain: judged-positive pairs (pp)
& +3.9 & +6.7 & +2.8 & +3.4 \\

Update gain: judged-negative pairs (pp)
& 0.0 & +1.6 & +1.1 & -2.8 \\

Update gain: positive pairs with incorrect source answers (pp)
& 0.0 & +2.1 & +3.6 & +6.6 \\

\bottomrule
\end{tabular}
}
\vspace{-5pt}
\end{table}

\paragraph{Semantic validity.}
Human annotators achieve agreement of $\kappa=0.812$
on GSM-Hard and $0.735$ on GPQA before adjudication.
Against the adjudicated labels, GPT-5-mini improves
both precision and recall over the backbone judge,
raising F1 from 88.89\% to 95.69\% on GSM-Hard
and from 80.92\% to 91.89\% on GPQA.
The improvements address different weaknesses:
on GSM-Hard, precision increases from 85.71\%
to 95.24\%, whereas GPQA shows a particularly
large recall improvement, from 77.78\% to 94.44\%.
These results support more accurate identification
of recipient-specific refinement opportunities,
through both rejecting invalid relations and
recovering useful relations that the backbone
judge overlooks.

\paragraph{Consistency and sensitivity.}
Improved semantic accuracy does not translate
uniformly into greater stability.
GPT-5-mini has slightly lower repeated agreement
on both datasets and greater sensitivity to
non-informative padding. On GPQA, its padding
flip rate is 8.3\%, compared with 2.5\% for
Qwen3-8B. Thus, consistency and semantic validity
capture distinct properties of the judge,
and sensitivity to input presentation remains
a limitation even with stronger refinement assessment.

\paragraph{Utility of imperfect reasoning.}
Across the evaluated subsets, judged-positive pairs
yield larger average update gains than judged-negative
pairs in all four configurations.
With GPT-5-mini, these gains are +6.7 versus +1.6
percentage points on GSM-Hard and +3.4 versus -2.8
points on GPQA.
Accepted sources with incorrect final answers
also yield gains of +2.1 and +6.6 points,
respectively, relative to target-only self-revision.
These findings support our central premise:
\textbf{imperfect reasoning states can contain useful
corrective information even when their final answers
are wrong}. Together, the semantic audit and update
results support refinement assessment as a means
of identifying and using this information to improve
collective reasoning.

\begingroup
\subsection{Refinement Execution and Retention through Readout}
\label{app:refinement_dynamics}

We examine how many updates agents complete and how the correctness of
the selected answers changes during refinement. Section~\ref{sec:refinement_dynamics}
traces a correction through final readout.
All experiments in this subsection use eight agents and the reasoning
backbone as the refinement judge.

\paragraph{Execution and candidate statistics.}
Table~\ref{tab:refinement_trajectories1} reports the mean number of completed
reasoning updates under the default limit $T=2$ and the percentage of
problems that terminate early because the execution-graph edge set is
unchanged between consecutive rounds. Initialization, topology-induction
calls, and final readout are excluded from the update count; failures and
timeouts are excluded from the early-stopping count. These statistics
come from the execution runs used for the controlled readout analysis,
separately from the roundwise-consensus diagnostic runs.

For final candidates, \textbf{Received} records actual receipt of peer
information during at least one update.
\textbf{W$\rightarrow$C} records an initially incorrect answer becoming correct in the final state; \textbf{C$\rightarrow$W} records the reverse transition. All three percentages use the pooled number of final candidate states as the denominator and are computed separately.

\begin{table}[!htbp]
\vspace{-10pt}
\centering
\caption{Execution and final-candidate statistics for default LoRIT.
Mean updates excludes initialization; early stopping denotes structural
termination before $T=2$. Received records actual receipt of peer
information. W$\rightarrow$C and C$\rightarrow$W record correctness
transitions from initialization to the final state. Candidate percentages
use the pooled number of final candidate states as the denominator.}
\label{tab:refinement_trajectories1}
\vspace{3pt}

\fontsize{9}{10}\selectfont
\renewcommand{\arraystretch}{1.0}
\setlength{\tabcolsep}{5pt}
\setlength{\aboverulesep}{0pt}
\setlength{\belowrulesep}{0pt}

\begin{tabular}{llccccc}
\toprule
& &
\multicolumn{2}{c}{
    \cellcolor{gray!20}\textbf{Refinement execution}}
&
\multicolumn{3}{c}{
    \cellcolor{gray!20}\textbf{Final candidates}} \\
\cmidrule(lr){3-4}
\cmidrule(lr){5-7}

Backbone & Dataset
& \shortstack{Mean\\updates}
& \shortstack{Early stop\\(\%)}
& \shortstack{Received\\(\%)}
& \shortstack{W$\rightarrow$C\\(\%)}
& \shortstack{C$\rightarrow$W\\(\%)} \\
\midrule

Qwen3-1.7B
& GSM-Hard & 1.58 & 42 & 69.82 & 13.31 & 1.49 \\
& GPQA     & 1.34 & 66 & 79.58 & 14.42 & 1.75 \\

\midrule

Qwen3-8B
& GSM-Hard & 1.77 & 23 & 67.39 & 9.25 & 1.21 \\
& GPQA     & 1.53 & 47 & 72.90 & 11.25 & 2.79 \\

\midrule

Qwen3-30B-A3B
& GSM-Hard & 1.35 & 65 & 56.15 & 6.57 & 1.82 \\
& GPQA     & 1.25 & 75 & 68.55 & 9.25 & 4.78 \\

\bottomrule
\end{tabular}
\vspace{-2pt}
\end{table}
The mean number of completed updates ranges from 1.25 to 1.77, with
23--75\% of problems terminating before the maximum.
Among final candidates, 56.15--79.58\% received peer information and
6.57--14.42\% changed from incorrect to correct.
\textbf{Corrections outnumber regressions in every setting}, yielding
a net accuracy improvement of 4.47--12.67 percentage points among the
selected candidates relative to those same agents' initial answers.
These results show that reasoning improvements survive candidate
selection and remain available to the final readout.
\par
\endgroup

\subsection{Heterogeneous Backbone LLMs}

To evaluate whether refinement-based collaboration remains effective across different backbone families, we construct heterogeneous agent teams using \texttt{Qwen3-8B}, \texttt{Mistral-3-8B}, and \texttt{GLM-4-9B}. Each team contains eight agents, with mixed configurations assigning four agents to each of two backbones. Table~\ref{tab:heterogeneous_agents} compares these configurations
with homogeneous teams. \textsc{LoRIT} consistently improves over the corresponding single-agent baselines across all team compositions and benchmarks. Among heterogeneous teams, the gains range from 7.30 to 8.73 percentage points on GSM-Hard and from 8.08 to 11.11 points on GPQA. These benefits also extend to coding: Mix~2 improves HumanEval pass@1 by 8.07 percentage points and MAB-Coding performance by 5.38 score points.

\begin{table}[htbp]
\centering
\vspace{-10pt}
\caption{Performance of \textsc{LoRIT} with homogeneous and
heterogeneous agent teams.
We report accuracy on GSM-Hard and GPQA, pass@1 on HumanEval,
and benchmark scores on MAB-Coding. All refinement judges in Mix teams are Qwen3-8B.}
\label{tab:heterogeneous_agents}
\vspace{4pt}

\renewcommand{\arraystretch}{1.05}
\setlength{\tabcolsep}{4pt}
\setlength{\aboverulesep}{0pt}
\setlength{\belowrulesep}{0pt}

\resizebox{\textwidth}{!}{
\begin{tabular}{l*{8}{c}}
\toprule

& \multicolumn{2}{c}{\cellcolor{gray!25}\textbf{GSM-Hard}}
& \multicolumn{2}{c}{\cellcolor{gray!25}\textbf{GPQA}}
& \multicolumn{2}{c}{\cellcolor{gray!25}\textbf{HumanEval}}
& \multicolumn{2}{c}{\cellcolor{gray!25}\textbf{MAB-Coding}} \\

\cmidrule{2-3}
\cmidrule{4-5}
\cmidrule{6-7}
\cmidrule{8-9}

\multicolumn{1}{c}{Agent Composition}
& Single Agent & \textsc{LoRIT}
& Single Agent & \textsc{LoRIT}
& Single Agent & \textsc{LoRIT}
& Single Agent & \textsc{LoRIT} \\
\midrule

All Qwen3-8B
& 63.91 & \textbf{72.30}
& 43.43 & \textbf{55.56}
& 86.96 & \textbf{92.55}
& 33.88 & \textbf{41.13} \\

All Mistral-3-8B
& 54.84 & \textbf{61.58}
& 34.34 & \textbf{43.93}
& 63.35 & \textbf{70.81}
& 30.17 & \textbf{34.63} \\

All GLM-4-9B
& 59.52 & \textbf{68.89}
& 38.89 & \textbf{45.96}
& 77.02 & \textbf{81.99}
& 32.63 & \textbf{39.13} \\
\midrule

Mix 1
& 58.25 & \textbf{66.98}
& 41.92 & \textbf{53.03}
& 80.75 & \textbf{87.58}
& 33.13 & \textbf{37.88} \\

Mix 2
& 61.54 & \textbf{70.24}
& 41.92 & \textbf{51.01}
& 82.61 & \textbf{90.68}
& 34.00 & \textbf{39.38} \\

Mix 3
& 57.18 & \textbf{64.48}
& 37.37 & \textbf{45.45}
& 73.91 & \textbf{78.88}
& 31.75 & \textbf{36.38} \\

\bottomrule
\end{tabular}
}

\vspace{4pt}
\parbox{\textwidth}{
\footnotesize
\textit{Team composition.}
Mix 1: 50\% Qwen3-8B + 50\% Mistral-3-8B;
Mix 2: 50\% Qwen3-8B + 50\% GLM-4-9B;
Mix 3: 50\% Mistral-3-8B + 50\% GLM-4-9B.
Each team contains eight agents.
}

\vspace{-4pt}
\end{table}

These results demonstrate that \textsc{LoRIT}'s collaborative gains extend beyond agents sharing a single backbone, supporting recipient-specific refinement as a common basis for communication across model families. However, no mixed configuration surpasses the all-Qwen3-8B team, indicating that backbone diversity alone does not
guarantee stronger collective performance. This distinction is central to \textsc{LoRIT}: different reasoning states are valuable when they contain actionable improvements
for one another. The consistent gains within heterogeneous teams support organizing collaboration around these concrete refinement opportunities, while the comparison with homogeneous teams underscores the continued importance of individual reasoning capability.

\subsection{Heterogeneous Agent pool}

\begin{figure}[htbp]
\centering

\begin{minipage}[t]{0.64\textwidth}
\vspace{0pt}
\centering

\fontsize{9}{10}\selectfont
\renewcommand{\arraystretch}{1.15}
\setlength{\tabcolsep}{3pt}
\setlength{\aboverulesep}{0pt}
\setlength{\belowrulesep}{0pt}

\resizebox{\linewidth}{!}{
\begin{tabular}{lcccc}
\toprule

& \multicolumn{2}{c}{
    \cellcolor{gray!20}\textbf{GPQA}}
& \multicolumn{2}{c}{
    \cellcolor{gray!20}\textbf{HumanEval}} \\

\cmidrule{2-3}
\cmidrule{4-5}

Metric
& Hetero.
& 30B Homo.
& Hetero.
& 30B Homo. \\
\midrule

Task performance (\%)
& 54.04 & 60.10 & 90.10 & 93.17 \\

Mean single-agent score (\%)
& 38.60 & 53.20 & 82.75 & 90.06 \\

\midrule

Refinement density $\bar{\rho}_D$ (\%)
& 40.3 & 31.8 & 39.8 & 24.0 \\

Mean component-edge count $\bar e_G$
& 2.94 & 1.49 & 3.25 & 2.02 \\

Mean SCC count $\bar k$
& 3.89 & 2.95 & 2.77 & 1.58 \\

\bottomrule
\end{tabular}
}

\par\vspace{5pt}
{\small (a) Performance and graph statistics}
\end{minipage}
\hfill
\begin{minipage}[t]{0.32\textwidth}
\vspace{0pt}
\centering

\includegraphics[width=\linewidth]{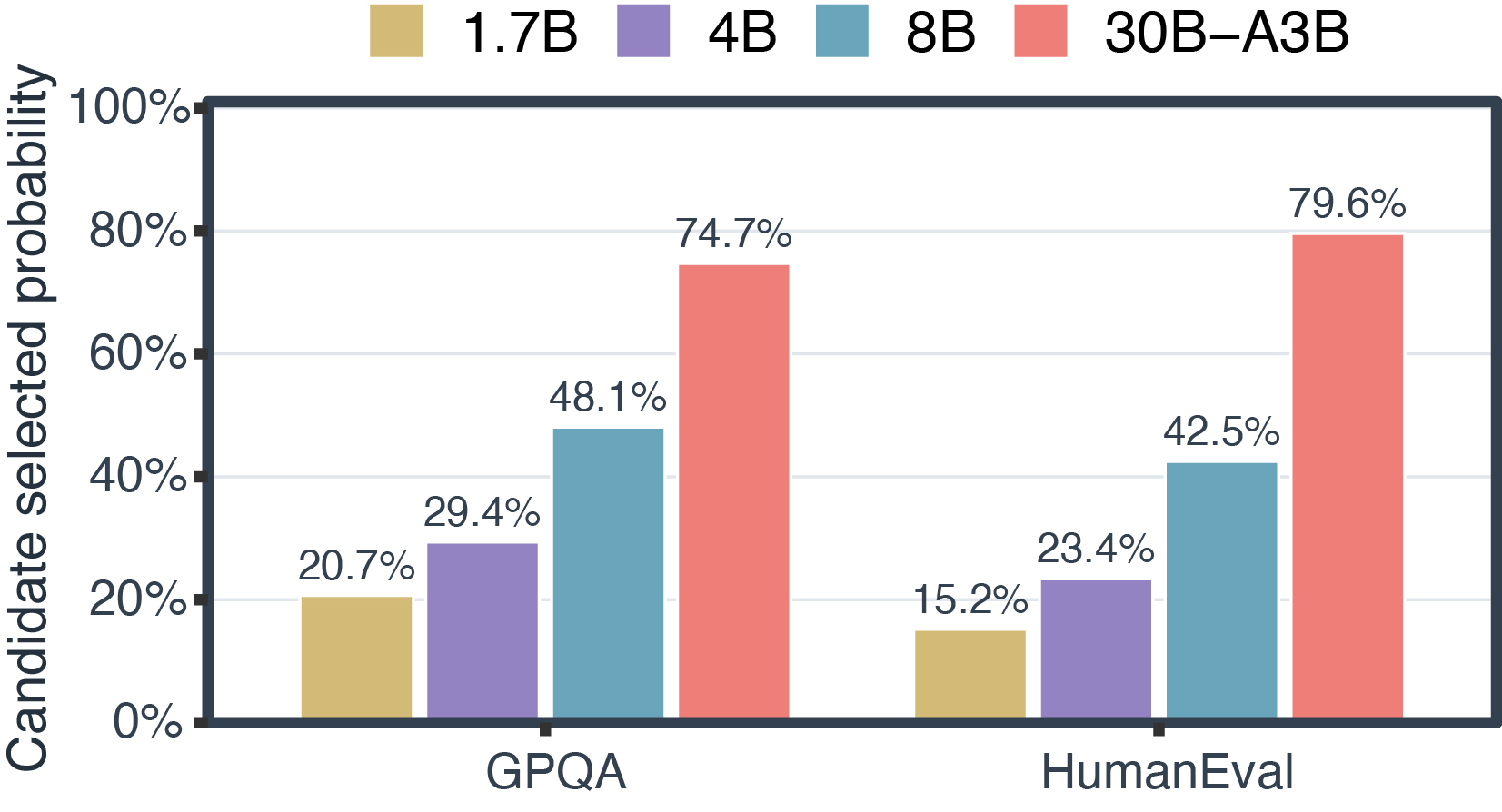}

\par\vspace{5pt}
{\small (b) Readout candidate selection}
\end{minipage}

\caption{
Heterogeneous collaboration and readout selection.
(a) Performance and graph statistics of heterogeneous
and homogeneous Qwen3-30B-A3B agent pools.
The heterogeneous pool contains two agents from each of
Qwen3-1.7B, 4B, 8B, and 30B-A3B;
the homogeneous pool contains eight Qwen3-30B-A3B agents.
Task performance is measured by accuracy on GPQA
and pass@1 on HumanEval.
(b) Mean readout candidate selection probability,
averaged over the two agents of each backbone
and all evaluation instances.
}
\label{fig:heterogeneous_analysis}

\end{figure}

To examine whether \textsc{LoRIT} can coordinate agents with unequal reasoning capabilities, we construct a heterogeneous pool containing two agents from each of \texttt{Qwen3-1.7B, 4B, 8B, 30B-A3B}. We compare this configuration with a homogeneous pool of eight \texttt{Qwen3-30B-A3B} agents on GPQA and HumanEval. This setting tests whether refinement-based communication can organize reasoning states of varying quality into effective collective solutions.

Figure~\ref{fig:heterogeneous_analysis}(a) shows that the heterogeneous pool improves from a mean single-agent accuracy of 38.60\% to 54.04\% on GPQA and from 82.75\% to 90.10\% pass@1 on HumanEval. These gains of 15.44 and 7.35 percentage points exceed the corresponding gains of 6.90 and 3.11 points in the homogeneous pool, measured against each pool's own mean single-agent performance. Collaboration therefore narrows the performance gap between the two pools, although the heterogeneous team remains 6.06 points below the homogeneous team on GPQA and 3.07 points below it on HumanEval. The heterogeneous pool also exhibits higher refinement density and more SCCs and component-level connections. Their coexistence with lower final performance highlights that the number of detected refinement relations alone does not determine collective reasoning quality.

Figure~\ref{fig:heterogeneous_analysis}(b) further shows that readout candidate selection favors stronger agents. The mean selection probability increases from 20.7\% for Qwen3-1.7B to 74.7\% for Qwen3-30B-A3B on GPQA, and from
15.2\% to 79.6\% on HumanEval. Thus, without explicitly ranking agents by model size, LoRIT more frequently retains states produced by stronger backbones, while still allowing weaker agents to participate in the final readout. These findings support refinement-specific coordination as a means of organizing uneven reasoning capabilities: it can narrow substantial differences in individual performance, but cannot fully compensate for the lower quality of the available reasonings.

\subsection{Tool and Memory Augmentation}

Real-world agent applications always involve tool use and memory. We augment \textsc{LoRIT} with a Python execution tool and persistent verification memory to examine whether executable feedback can further strengthen refinement-based collaboration. \textbf{Each agent can propose up to three Python checks within its reasoning state.} These checks are executed in a separate process with resource and time limits, and the execution results are returned to the agent. \textbf{Memory is implemented as a programmatically maintained verification ledger: records of previously passed checks
are carried forward across reasoning updates, and newly
passed checks are added to the ledger.} This mechanism preserves verification records across rounds without relying on agents to reproduce them in each response.

\begin{table}[htbp]
\centering
\vspace{-12pt}
\caption{Tool and memory ablation on Qwen3-4B.
We report accuracy (\%) on GSM-Hard and pass@1 (\%)
on HumanEval.}
\label{tab:tool_memory1}
\vspace{4pt}

\renewcommand{\arraystretch}{1.15}
\setlength{\tabcolsep}{12pt}
\setlength{\aboverulesep}{0pt}
\setlength{\belowrulesep}{0pt}

\begin{tabular}{lcc}
\toprule
Method & \cellcolor{gray!20}\textbf{GSM-Hard} & \cellcolor{gray!20}\textbf{HumanEval} \\
\midrule

Single Agent
& 56.97 & 79.50 \\

Self-Consistency
& 60.44 & 81.37 \\

\midrule

\textsc{LoRIT} w/o Tool \& Memory
& 67.02 & 86.34 \\

\textsc{LoRIT} with Tool \& Memory
& \textbf{70.10} & \textbf{88.20} \\

\bottomrule
\end{tabular}
\vspace{-5pt}
\end{table}

Table~\ref{tab:tool_memory1} shows that the joint augmentation improves performance on both benchmarks with Qwen3-4B. GSM-Hard accuracy increases from 67.02\% to 70.10\%, while HumanEval pass@1 increases from 86.34\% to 88.20\%, yielding gains of 3.08 and 1.86 percentage points, respectively. LoRIT already outperforms Single Agent and Self-Consistency without these components, and adding tool execution and memory further strengthens its performance. These results suggest that refinement-based communication and explicit verification provide complementary support for collective reasoning.
Refinement assessment identifies which peer states can
improve a recipient's reasoning, while tool execution supplies
concrete feedback and memory keeps prior verification records
available during subsequent revisions.
The additional gains show that LoRIT can incorporate these
resources to improve collective solutions beyond collaboration
based solely on generated reasoning.

\subsection{Accuracy--Cost Trade-offs}

\begin{figure}[htbp]
\vspace{-10pt}
\centering
\includegraphics[width=\textwidth]{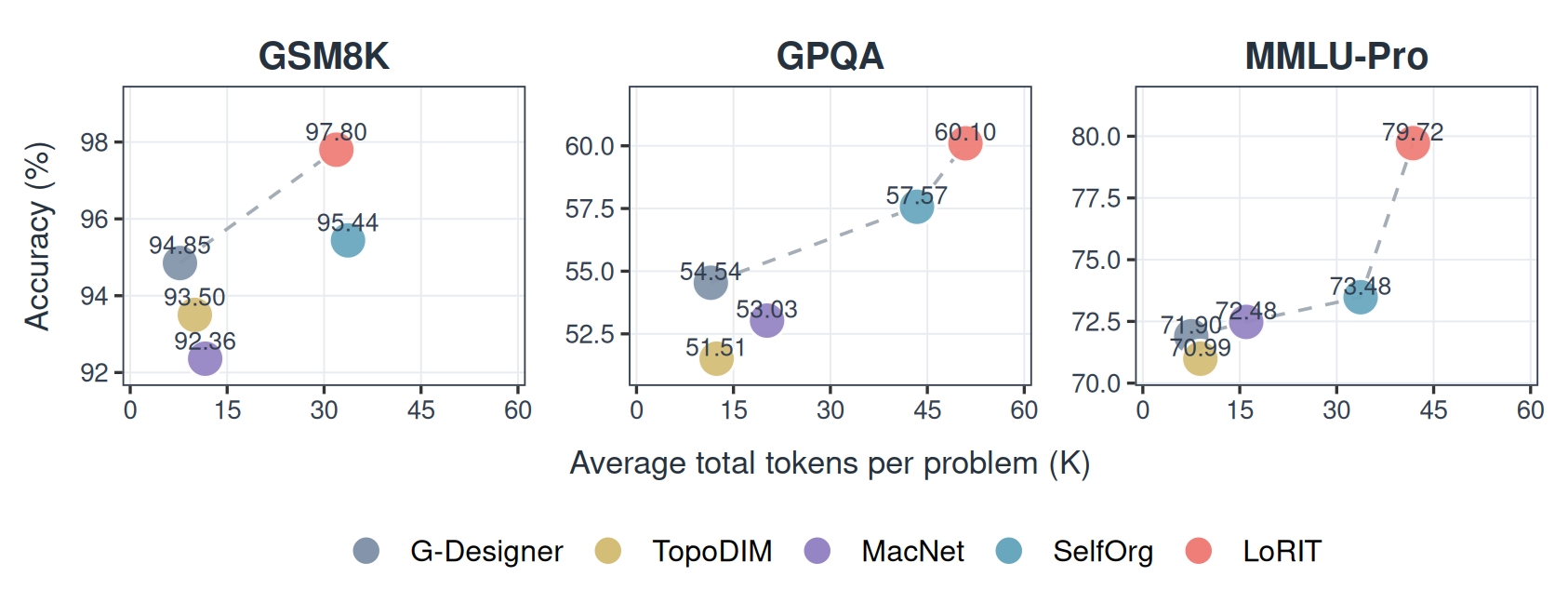}
\vspace{-10pt}
\caption{
Accuracy--cost trade-offs with Qwen3-30B-A3B. Token consumption includes all inference stages and is averaged per problem. Dashed lines connect empirically non-dominated methods: no other evaluated method achieves at least the same accuracy with no greater token cost and a strict improvement in either dimension. Connecting segments are visual guides only.
}
\label{fig:token_accuracy_30b}
\end{figure}

\begin{figure}[htbp]
\vspace{-10pt}
\centering
\includegraphics[width=\textwidth]{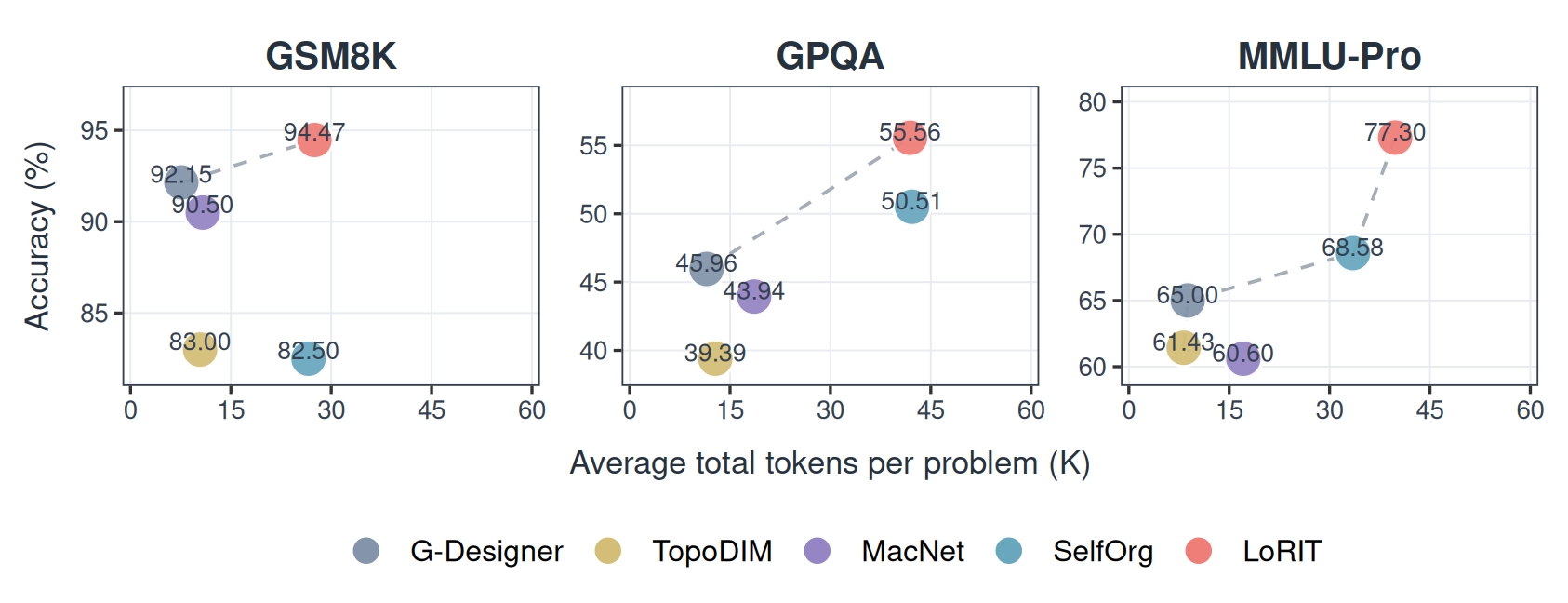}
\vspace{-10pt}
\caption{
Accuracy--cost trade-offs with Qwen3-8B. Token consumption includes all inference stages and is averaged per problem. Dashed lines connect empirically non-dominated methods: no other evaluated method achieves at least the same accuracy with no greater token cost and a strict improvement in either dimension. Connecting segments are visual guides only.
}
\label{fig:token_accuracy_8b}
\end{figure}

\begin{figure}[!htbp]
\vspace{-10pt}
\centering
\includegraphics[width=\textwidth]{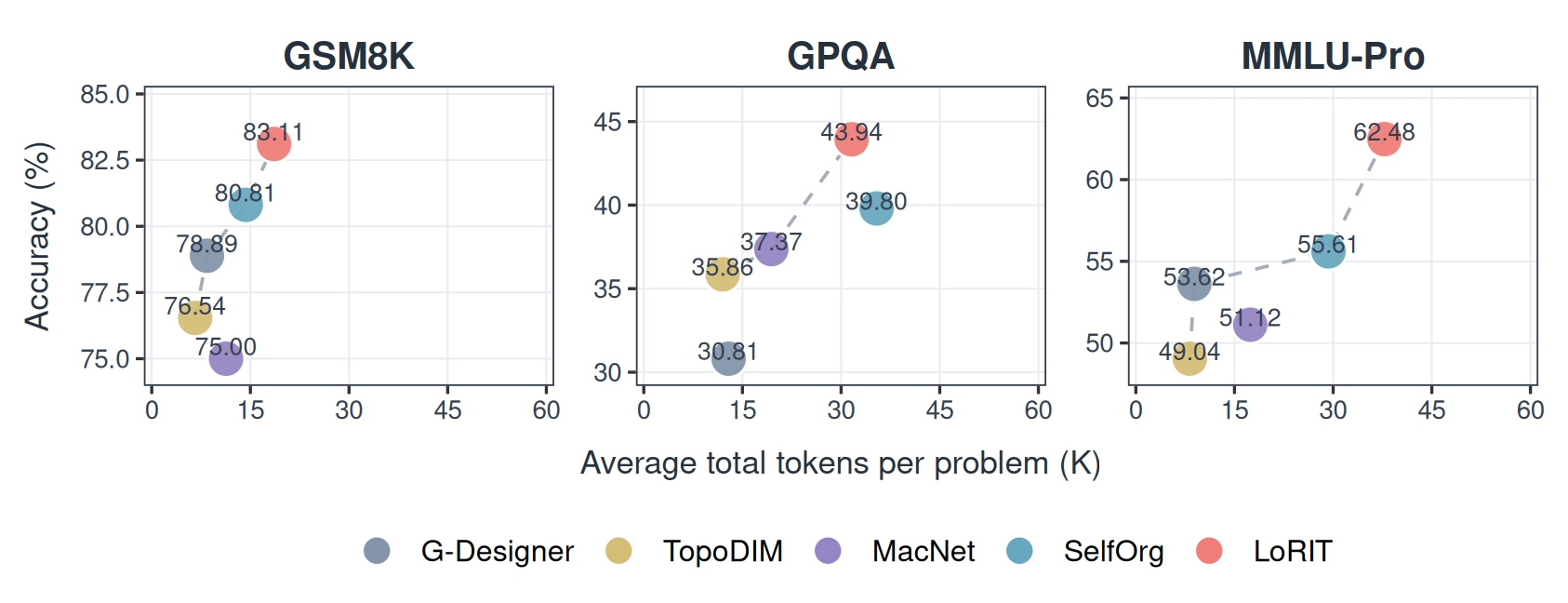}
\vspace{-10pt}
\caption{
Accuracy--cost trade-offs with Qwen3-1.7B. Token consumption includes all inference stages and is averaged per problem. Dashed lines connect empirically non-dominated methods: no other evaluated method achieves at least the same accuracy with no greater token cost and a strict improvement in either dimension. Connecting segments are visual guides only.
}
\label{fig:token_accuracy_1.7b}
\end{figure}

We examine the inference cost of \textsc{LoRIT} across Qwen3-1.7B, 8B, and 30B-A3B on GSM8K, GPQA, and MMLU-Pro. Figures~\ref{fig:token_accuracy_1.7b},
\ref{fig:token_accuracy_8b}, and \ref{fig:token_accuracy_30b} compare accuracy against average total token consumption per problem within each backbone setting. Token accounting includes all inference stages, including reasoning, refinement assessment, and final readout where applicable. The dashed lines connect empirically non-dominated methods: a method is dominated if another achieves at least the same accuracy with no greater token consumption, with a strict improvement in at least one dimension. These lines visualize the observed Pareto frontier. The connecting segments do not represent measured intermediate configurations.

\textbf{LoRIT achieves the highest accuracy and lies on the empirical Pareto frontier in all nine backbone--benchmark settings.} Its gains do not uniformly require greater token consumption. On GPQA, LoRIT improves over SelfOrg by 4.04 percentage points with Qwen3-1.7B while reducing token consumption by approximately 10.7\%. With Qwen3-8B, it improves GPQA accuracy by 5.05 points at slightly lower cost, using 41.9K versus 42.2K tokens. Similarly, on GSM8K with Qwen3-30B-A3B, LoRIT increases accuracy by 2.36 points while using approximately 5.3\% fewer tokens. With Qwen3-8B on GSM8K, a 3.4\% increase in token consumption corresponds to an 11.97-point accuracy improvement over SelfOrg. These comparisons show that LoRIT's performance advantages cannot be explained solely by greater inference expenditure.

The trade-off nevertheless depends on the task. On MMLU-Pro, LoRIT improves over SelfOrg by 6.24--8.72 percentage points across the three backbones, with approximately 18.8--29.0\% higher token consumption. Methods such as G-Designer offer substantially lower token costs, but attain lower accuracy. LoRIT therefore extends the high-accuracy end of the observed trade-off across backbone scales. \textbf{Its component-level minimality guarantee preserves refinement reachability with minimal inter-component connectivity, while end-to-end inference cost also includes assessing refinement relations and updating reasoning states.} The results demonstrate both opportunities for improving accuracy at comparable or lower cost and settings where additional computation enables stronger collective reasoning.

\begingroup
\subsection{Comparison with Multi-Agent Debate}
\label{app:debate_comparison}

We compare \textsc{LoRIT} with Debate-Du~\citep{du2023improving}
and MAD~\citep{liang2024encouraging} using Qwen3-1.7B,
Qwen3-8B, and Qwen3-30B-A3B on GSM-Hard and GPQA.
For Debate-Du, we evaluate the default configuration of three
agents with two debate cycles. We also evaluate an eight-agent
configuration that matches \textsc{LoRIT}'s agent count while
retaining two debate cycles. MAD retains the default debate
configuration and native role prompts provided by its official
implementation.

\begin{table}[!htbp]
\vspace{-10pt}
\centering
\caption{
Comparison with multi-agent debate across Qwen3 backbones.
For Debate-Du, $N\times C$ denotes the number of debating
agents and debate cycles. We report accuracy (\%), average
total input and output tokens per problem (K), and mean
end-to-end inference latency per problem (s).
Both cost metrics cover all inference stages.
Latency measures elapsed wall-clock time from initialization
to final-answer production.
}
\label{tab:mad_comparison1}
\vspace{4pt}

\renewcommand{\arraystretch}{1.12}
\setlength{\tabcolsep}{4pt}
\setlength{\aboverulesep}{0pt}
\setlength{\belowrulesep}{0pt}

\resizebox{\linewidth}{!}{
\begin{tabular}{ll*{6}{c}}
\toprule
& &
\multicolumn{3}{c}{\cellcolor{gray!20}\textbf{GSM-Hard}}
&
\multicolumn{3}{c}{\cellcolor{gray!20}\textbf{GPQA}} \\
\cmidrule(lr){3-5}
\cmidrule(lr){6-8}
Backbone & Method
& Acc. & Tokens (K) & Latency (s)
& Acc. & Tokens (K) & Latency (s) \\
\midrule

Qwen3-1.7B
& Debate-Du ($3\times2$, default)
& 51.09 & 4.9 & 11.5
& 32.82 & 10.1 & 21.8 \\
& Debate-Du ($8\times2$)
& 56.58 & 22.4 & 42.6
& 36.36 & 38.6 & 72.9 \\
& MAD (default)
& 50.25 & 16.5 & 36.5
& 32.82 & 21.5 & 44.8 \\
& \textsc{LoRIT}
& \textbf{64.31} & 21.7 & 42.3
& \textbf{43.94} & 33.4 & 59.9 \\

\midrule

Qwen3-8B
& Debate-Du ($3\times2$, default)
& 59.81 & 7.0 & 16.7
& 44.44 & 12.8 & 26.5 \\
& Debate-Du ($8\times2$)
& 63.75 & 36.8 & 70.5
& 47.98 & 52.4 & 102.2 \\
& MAD (default)
& 57.16 & 18.3 & 42.5
& 40.91 & 33.8 & 69.8 \\
& \textsc{LoRIT}
& \textbf{72.30} & 25.3 & 51.1
& \textbf{55.56} & 41.9 & 81.7 \\

\midrule

Qwen3-30B-A3B
& Debate-Du ($3\times2$, default)
& 70.95 & 13.5 & 31.2
& 54.04 & 15.6 & 33.8 \\
& Debate-Du ($8\times2$)
& 73.54 & 39.4 & 78.4
& 55.05 & 57.8 & 116.7 \\
& MAD (default)
& 71.08 & 24.1 & 53.6
& 51.01 & 36.1 & 76.0 \\
& \textsc{LoRIT}
& \textbf{79.74} & 33.4 & 66.5
& \textbf{60.10} & 43.5 & 85.1 \\

\bottomrule
\end{tabular}
}
\end{table}

Table~\ref{tab:mad_comparison1} shows that
\textbf{\textsc{LoRIT} achieves the highest accuracy in all
six backbone--benchmark settings}. Compared with eight-agent
Debate-Du, it improves accuracy by 5.05--8.55 percentage points
while using fewer tokens and achieving lower mean latency
in every setting. The default Debate-Du and MAD configurations
use fewer tokens and have lower latency, with lower accuracy
across all settings. These comparisons demonstrate the value
of refinement-based coordination when communication involves
the same number of agents, alongside the accuracy--cost choices
offered by the default debate configurations.
\par
\endgroup

\section{Ablation Studies on \textsc{LoRIT}}
\label{app:ablations}

\subsection{Scaling the Agent Pool}

We examine how the number of collaborating agents affects \textsc{LoRIT} by varying the pool size from 5 to 25 with Qwen3-8B. As shown in Table~\ref{tab:agent_scaling1}, larger pools provide modest improvements, but the gains are not monotonic across tasks. Increasing the pool from the default eight agents to 25 improves GSM-Hard accuracy from 72.30\% to 74.89\% and MMLU accuracy from 85.16\% to 86.01\%. HumanEval pass@1 peaks at 95.03\% with 15 agents, then decreases to 94.41\% with 20 or 25 agents.

\begin{table}[htbp]
\centering
\vspace{-12pt}
\caption{Effect of agent count on \textsc{LoRIT}
with Qwen3-8B.
We report accuracy (\%) on GSM-Hard and MMLU,
and pass@1 (\%) on HumanEval.}
\label{tab:agent_scaling1}
\vspace{4pt}

\renewcommand{\arraystretch}{1.15}
\setlength{\tabcolsep}{12pt}
\setlength{\aboverulesep}{0pt}
\setlength{\belowrulesep}{0pt}

\begin{tabular}{lccc}
\toprule
Number of Agents & \cellcolor{gray!20}\textbf{GSM-Hard} &  \cellcolor{gray!20}\textbf{MMLU}&\cellcolor{gray!20}\textbf{HumanEval}  \\
\midrule

n=5
& 73.05 & 84.69 & 90.68 \\

n=8
& 72.30 & 85.16 & 92.55 \\

n=10
& 72.58 & 84.50 & 91.93 \\

n=15
& 73.55 & 85.95 & 95.03 \\

n=20
& 74.02 & 85.46 & 94.41 \\

n=25
& 74.89 & 86.01 & 94.41 \\

\bottomrule
\end{tabular}
\vspace{-5pt}
\end{table}

These results suggest that additional agents do not automatically provide proportionally more useful complementary reasoning. Meanwhile, exhaustive directional refinement assessment requires $N(N-1)$ judgments per topology induction. Increasing the pool from eight to 25 agents therefore raises the number of judgments from 56 to 600, approximately a 10.7-fold increase. The modest performance gains relative to this growth in assessment overhead support retaining eight agents as a practical default. More broadly, the results reinforce the importance of identifying useful refinement opportunities within a team: expanding the pool alone does not consistently translate into stronger collective reasoning.

\begingroup
\subsection{Impact of Agent Role Composition}
\label{app:role_composition1}

We examine how role composition affects \textsc{LoRIT} across
mathematical and scientific reasoning tasks. We compare three
eight-agent configurations: \textbf{Mixed-domain}, the default
pool of eight distinct roles; \textbf{Generalist}, eight agents
sharing the General Assistant prompt; and \textbf{Mathematical
specialists}, eight agents assigned the roles of Mathematical
Modeler, Algebraist, Arithmetic Specialist, Geometry Specialist,
Probability and Combinatorics Specialist, Units and Proportions
Specialist, Mathematical Logician, and Mathematical Verifier.
The mathematical role pool remains the same on GSM8K, GSM-Hard,
AIME, and GPQA.

Within each backbone, we hold the evaluation questions, agent
count, refinement judge, readout procedure, decoding settings,
and maximum update count fixed, changing only the role prompts.
Initial responses are generated separately for each configuration
because role conditioning is applied during initialization.

\begin{table}[!htbp]
\vspace{-10pt}
\centering
\caption{
Role-composition ablation of \textsc{LoRIT}.
Mixed-domain uses the default eight distinct roles;
Generalist uses eight General Assistant agents;
Mathematical specialists assigns the eight agents distinct
mathematics-focused roles, with the same role pool used across
all four benchmarks. All configurations use the reasoning
backbone as the refinement judge. We report accuracy (\%).
}
\label{tab:role_ablation1}
\vspace{4pt}

\fontsize{8}{10}\selectfont
\renewcommand{\arraystretch}{1.02}
\setlength{\tabcolsep}{4pt}
\setlength{\aboverulesep}{0pt}
\setlength{\belowrulesep}{0pt}

\resizebox{\linewidth}{!}{
\begin{tabular}{llcccc}
\toprule
Backbone & Role composition
& \cellcolor{gray!20}\textbf{GSM8K}
& \cellcolor{gray!20}\textbf{GSM-Hard}
& \cellcolor{gray!20}\textbf{AIME}
& \cellcolor{gray!20}\textbf{GPQA} \\
\midrule

Qwen3-1.7B
& Mixed-domain (default)
& 83.11 & 64.31 & 18.89 & \textbf{43.94} \\
& Generalist
& 82.49 & 62.47 & 18.89 & 42.42 \\
& Mathematical specialists
& \textbf{85.75} & \textbf{67.28}
& \textbf{22.22} & 40.91 \\

\midrule

Qwen3-8B
& Mixed-domain (default)
& 94.47 & 72.30 & 31.11 & \textbf{55.56} \\
& Generalist
& 92.15 & 71.52 & 30.00 & 53.54 \\
& Mathematical specialists
& \textbf{95.41} & \textbf{73.98}
& \textbf{34.44} & 52.02 \\

\midrule

Qwen3-30B-A3B
& Mixed-domain (default)
& 97.80 & 79.74 & 36.67 & \textbf{60.10} \\
& Generalist
& 97.12 & 78.89 & 37.78 & 58.59 \\
& Mathematical specialists
& \textbf{98.30} & \textbf{81.02}
& \textbf{41.11} & 56.57 \\

\bottomrule
\end{tabular}
}
\end{table}

Table~\ref{tab:role_ablation1} shows that
\textbf{domain-aligned mathematical roles improve accuracy
in all nine mathematical backbone--benchmark settings}.
Relative to the mixed-domain pool, mathematical specialists
gain 0.50--2.64 percentage points on GSM8K, 1.28--2.97 points
on GSM-Hard, and 3.33--4.44 points on AIME. The same mathematical
role pool reduces GPQA accuracy by 3.03--3.54 points, with
Mixed-domain achieving the highest GPQA accuracy at every
backbone scale. \textbf{The benefits of role specialization
depend on task alignment, with reduced generality outside
the specialized domain.} These results support using the
mixed-domain pool as a common configuration across heterogeneous
benchmarks, while domain-aligned role design further improves
\textsc{LoRIT} on specific tasks.
\par
\endgroup

\begingroup
\subsection{Independent Synthesis and Budget Controls}
\label{app:communication_controls}

We examine the benefits of refinement updates under a shared readout
procedure and compare \textsc{LoRIT} with independent sampling at a
similar inference budget.

\paragraph{Independent synthesis.}
Within each backbone and benchmark, all conditions reuse the same eight
initial role-conditioned responses.
\textbf{Initial synthesis} directly synthesizes these responses;
\textbf{LoRIT + all-state synthesis} applies refinement and then synthesizes
all eight final states. Both use the same readout model, neutral synthesis
prompt, decoding settings, and input and output limits. The neutral
prompt asks the model to solve the problem using the supplied states
without characterizing any candidate as refinement-maximal.
\textbf{Full LoRIT} retains source-component selection and its native
readout procedure.

\begin{table}[!htbp]
\vspace{-10pt}
\centering
\caption{Independent synthesis versus refinement-based collaboration.
All conditions reuse the same eight initial role-conditioned responses
within each backbone and benchmark. Initial synthesis and LoRIT +
all-state synthesis share the same readout procedure; Full LoRIT uses
its native readout. We report accuracy (\%).}
\label{tab:independent_synthesis1}
\vspace{3pt}

\fontsize{8}{10}\selectfont
\renewcommand{\arraystretch}{1.0}
\setlength{\tabcolsep}{8pt}
\setlength{\aboverulesep}{0pt}
\setlength{\belowrulesep}{0pt}

\begin{tabular}{llcc}
\toprule
Backbone & Method
& \cellcolor{gray!20}\textbf{GSM-Hard}
& \cellcolor{gray!20}\textbf{GPQA} \\
\midrule

Qwen3-1.7B
& Initial synthesis & 54.58 & 36.36 \\
& LoRIT + all-state synthesis & 62.09 & 40.40 \\
& Full \textsc{LoRIT} & \textbf{64.31} & \textbf{43.94} \\

\midrule

Qwen3-8B
& Initial synthesis & 64.55 & 47.47 \\
& LoRIT + all-state synthesis & 68.87 & 50.51 \\
& Full \textsc{LoRIT} & \textbf{72.30} & \textbf{55.56} \\

\midrule

Qwen3-30B-A3B
& Initial synthesis & 73.80 & 55.56 \\
& LoRIT + all-state synthesis & 77.58 & 58.08 \\
& Full \textsc{LoRIT} & \textbf{79.74} & \textbf{60.10} \\

\bottomrule
\end{tabular}
\vspace{-3pt}
\end{table}

Table~\ref{tab:independent_synthesis1} shows that
\textbf{refinement improves the states supplied to a shared readout
procedure}. Relative to initial synthesis, synthesizing all final states
increases accuracy by 3.78--7.51 percentage points on GSM-Hard and
2.52--4.04 points on GPQA. Full \textsc{LoRIT} further improves accuracy
over all-state synthesis by 2.02--5.05 points across the six settings,
combining refinement updates with its native candidate selection and
readout procedure.

\begin{table}[!htbp]
\vspace{-10pt}
\centering
\caption{Comparison with budget-matched Self-Consistency (SC).
SC's independent sampling budget is adjusted separately for each
backbone and benchmark to approximately match LoRIT's average token
consumption. We report accuracy (\%) and average total input and output
tokens per problem (K), including all inference stages.}
\label{tab:budget_matched_sc1}
\vspace{3pt}

\fontsize{9}{10}\selectfont
\renewcommand{\arraystretch}{1.0}
\setlength{\tabcolsep}{6pt}
\setlength{\aboverulesep}{0pt}
\setlength{\belowrulesep}{0pt}

\begin{tabular}{llcccc}
\toprule
& &
\multicolumn{2}{c}{\cellcolor{gray!20}\textbf{GSM-Hard}}
&
\multicolumn{2}{c}{\cellcolor{gray!20}\textbf{GPQA}} \\
\cmidrule(lr){3-4}
\cmidrule(lr){5-6}

Backbone & Method
& Acc. & Tokens (K)
& Acc. & Tokens (K) \\
\midrule

Qwen3-1.7B
& Budget-matched SC
& 53.58 & 21.8 & 33.33 & 33.2 \\
& Full \textsc{LoRIT}
& \textbf{64.31} & 21.7 & \textbf{43.94} & 33.4 \\

\midrule

Qwen3-8B
& Budget-matched SC
& 66.09 & 25.3 & 47.47 & 42.1 \\
& Full \textsc{LoRIT}
& \textbf{72.30} & 25.3 & \textbf{55.56} & 41.9 \\

\midrule

Qwen3-30B-A3B
& Budget-matched SC
& 74.19 & 33.5 & 54.04 & 43.7 \\
& Full \textsc{LoRIT}
& \textbf{79.74} & 33.4 & \textbf{60.10} & 43.5 \\

\bottomrule
\end{tabular}
\vspace{-5pt}
\end{table}

\paragraph{Self-Consistency configuration and budget matching.}
The standard Self-Consistency (SC) baseline generates 50 independent
reasoning trajectories using the General Assistant prompt, temperature
$0.5$, and a maximum generation length of 8,192 tokens, followed by
majority-vote answer aggregation.
For the budget comparison, we adjust SC's independent sampling budget
separately for each backbone and benchmark to approximately match
\textsc{LoRIT}'s average total token consumption. Sampling stops between
completed responses, and aggregation retains majority voting.
We count input and output tokens across all inference stages, including
refinement assessment and final readout for \textsc{LoRIT}.

As shown in Table~\ref{tab:budget_matched_sc1},
\textbf{\textsc{LoRIT} achieves higher accuracy than independent sampling
and majority voting at approximately matched token budgets}.
The gains are 5.55--10.73 percentage points on GSM-Hard and
6.06--10.61 points on GPQA, while average token consumption differs by
at most approximately $0.6\%$. These results support the value of
refinement-based collaboration in allocating inference computation.
\par
\endgroup

\subsection{Topology Construction Ablation}

We isolate the effects of transitive reduction, cross-SCC broadcast, and dynamic topology re-induction with Qwen3-8B. Table~\ref{tab:topology_ablation1} shows that full \textsc{LoRIT} achieves the highest accuracy on both benchmarks. Compared with directly executing the refinement graph $\mathcal{D}$, it improves accuracy by 3.45 percentage points on GSM-Hard and 6.07 points on GPQA, while reducing total token consumption by approximately 35.7\% and 52.7\%, respectively. Thus, the benefits extend beyond identifying refinement relations to how these relations are organized for communication.

\begin{table}[htbp]
\centering
\vspace{-10pt}
\caption{Ablation of topology construction and dynamic
re-induction in \textsc{LoRIT} with Qwen3-8B.
TR denotes transitive reduction.
Original retains directly judged cross-SCC edges,
whereas Broadcast expands component-level connections
into all-to-all communication between their member agents.
All variants retain the original intra-SCC edges.
We report accuracy (\%) and average total tokens
per problem (K).}
\label{tab:topology_ablation1}
\vspace{4pt}

\renewcommand{\arraystretch}{1.15}
\setlength{\tabcolsep}{4pt}
\setlength{\aboverulesep}{0pt}
\setlength{\belowrulesep}{0pt}

\resizebox{\textwidth}{!}{
\begin{tabular}{lccc*{4}{c}}
\toprule

& & &
& \multicolumn{2}{c}{
    \cellcolor{gray!20}\textbf{GSM-Hard}}
& \multicolumn{2}{c}{
    \cellcolor{gray!20}\textbf{GPQA}} \\

\cmidrule{5-6}
\cmidrule{7-8}

Variant
& Dynamic & TR & Cross-SCC Links
& Acc. & Tokens
& Acc. & Tokens \\
\midrule

Direct refinement graph $\mathcal{D}$
& Yes & No & Original
& 68.85 & 39.8 & 49.49 & 88.5 \\

Without TR
& Yes & No & Broadcast
& 71.78 & 36.7 & 53.54 & 86.7 \\

Without cross-SCC broadcast
& Yes & Yes & Original
& 70.42 & 17.4 & 51.52 & 20.1 \\

\textbf{Full \textsc{LoRIT}}
& Yes & Yes & Broadcast
& \textbf{72.30} & 25.6
& \textbf{55.56} & 41.9 \\

\midrule

Frozen topology
& No & Yes & Broadcast
& 71.05 & 26.1 & 52.02 & 44.8 \\

\bottomrule
\end{tabular}
}
\end{table}

\textbf{Transitive reduction improves the observed accuracy--cost trade-off.} With cross-SCC broadcast retained, applying TR reduces token consumption by 30.2\% on GSM-Hard and 51.7\% on GPQA, while improving accuracy by 0.52 and 2.02 percentage points. The same direction of improvement holds without broadcast. These results support removing transitively redundant component connections: preserving refinement reachability does not require retaining every direct communication route, and additional connections do not necessarily improve finite-round reasoning.

\textbf{Cross-SCC broadcast contributes to accuracy at an additional computational cost.}
Relative to retaining only directly judged edges between
connected components, broadcast improves accuracy by
1.88 points on GSM-Hard and 4.04 points on GPQA.
Token consumption increases from 17.4K to 25.6K and
from 20.1K to 41.9K, respectively.
This comparison highlights the complementary roles of
component-level reduction and agent-level information
distribution.
TR removes redundant routes between components, whereas
broadcast makes incoming reasoning directly available
to their member agents.
The lowest-cost configuration therefore differs from
the configuration achieving the highest accuracy.

Finally, \textbf{dynamic re-induction outperforms a topology
frozen after initialization by 1.25 points on GSM-Hard
and 3.54 points on GPQA.}
Its cost effect is task-dependent: token consumption
decreases slightly on GSM-Hard but increases on GPQA.
The accuracy gains support reassessing recipient-specific
refinement opportunities as reasoning evolves.
An initially useful communication structure need not
remain equally effective after agents revise their states,
making topology adaptation an important part of
LoRIT's refinement-based coordination.

\begingroup
\subsection{Sensitivity to the Number of Refinement Updates}
\label{app:round_sensitivity}

We use $T=2$ as the default maximum number of refinement
updates. The first update incorporates peer information under
the initial topology, while the second, when early stopping
is not triggered, allows agents to use the topology reconstructed
from the revised states. This enables adaptive communication
while limiting repeated refinement assessment and response
generation. Our preliminary experiments suggested that $T=2$
provides a practical balance between accuracy and token cost.

The execution statistics in Table~\ref{tab:refinement_trajectories1}
show that the mean number of completed updates ranges from
1.25 to 1.77, with 23--75\% of problems terminating before
the default maximum. Update counts exclude initialization,
topology-induction calls, and final readout. Structural early
stopping occurs when the execution-graph edge set remains
unchanged between consecutive rounds.

We further vary $T\in\{1,2,3,4\}$ with Qwen3-1.7B,
Qwen3-8B, and Qwen3-30B-A3B on GSM-Hard and GPQA.
Within each backbone and benchmark, all conditions reuse
the same eight initial responses and retain the same
refinement judge, readout procedure, decoding settings,
and structural early-stopping rule.

\begin{table}[!htbp]
\vspace{-10pt}
\centering
\caption{
Sensitivity to the maximum number of refinement updates.
We report accuracy (\%), average total input and output
tokens per problem (K), and the mean number of completed
updates, excluding initialization. Token consumption includes
all inference stages. Structural early stopping remains enabled.
}
\label{tab:round_ablation1}
\vspace{4pt}

\renewcommand{\arraystretch}{1.12}
\setlength{\tabcolsep}{5pt}
\setlength{\aboverulesep}{0pt}
\setlength{\belowrulesep}{0pt}

\resizebox{\linewidth}{!}{
\begin{tabular}{lc*{6}{c}}
\toprule
& &
\multicolumn{3}{c}{\cellcolor{gray!20}\textbf{GSM-Hard}}
&
\multicolumn{3}{c}{\cellcolor{gray!20}\textbf{GPQA}} \\
\cmidrule(lr){3-5}
\cmidrule(lr){6-8}
Backbone & Maximum $T$
& Acc. & Tokens (K) & Mean updates
& Acc. & Tokens (K) & Mean updates \\
\midrule

Qwen3-1.7B
& 1
& 58.48 & 12.9 & 1.00
& 40.40 & 18.8 & 1.00 \\
& 2 (default)
& 64.31 & 21.7 & 1.58
& 43.94 & 33.4 & 1.34 \\
& 3
& 66.54 & 35.7 & 2.09
& 44.95 & 50.9 & 1.61 \\
& 4
& 65.84 & 50.1 & 2.39
& 44.95 & 66.4 & 1.77 \\

\midrule

Qwen3-8B
& 1
& 68.54 & 15.1 & 1.00
& 50.51 & 22.0 & 1.00 \\
& 2 (default)
& 72.30 & 25.3 & 1.77
& 55.56 & 41.9 & 1.53 \\
& 3
& 73.48 & 41.5 & 2.23
& 56.57 & 58.9 & 1.98 \\
& 4
& 72.09 & 55.2 & 2.50
& 54.55 & 75.5 & 2.21 \\

\midrule

Qwen3-30B-A3B
& 1
& 77.88 & 18.5 & 1.00
& 56.57 & 23.8 & 1.00 \\
& 2 (default)
& 79.74 & 33.4 & 1.35
& 60.10 & 43.5 & 1.25 \\
& 3
& 79.05 & 50.1 & 1.59
& 60.10 & 61.7 & 1.41 \\
& 4
& 79.57 & 67.5 & 1.70
& 61.11 & 78.4 & 1.52 \\

\bottomrule
\end{tabular}
}
\end{table}

Table~\ref{tab:round_ablation1} supports
\textbf{$T=2$ as a favorable accuracy--cost trade-off}.
Increasing the update limit from one to two improves accuracy by
1.86--5.83 percentage points across the six settings.
Increasing the limit to three yields gains of at most
2.23 points over $T=2$, while increasing token consumption
by 40.6--64.5\%. Further increases produce mixed accuracy
changes and higher token costs, supporting the default
two-update limit.
\par
\endgroup

\begingroup
\subsection{Source-Component Readout Analysis}
\label{app:readout_analysis}

We examine source-component selection with Qwen3-0.6B,
Qwen3-1.7B, and Qwen3-8B on GSM-Hard and GPQA, reusing
the same eight final states and final graph for each problem.
\textbf{Native} is the original recorded readout: return a
singleton's answer directly; otherwise synthesize states in
source SCCs with the original prompt. \textbf{Source}
synthesizes states in source SCCs (zero-indegree components);
\textbf{All-state} synthesizes all eight states; and
\textbf{Random} synthesizes a random subset of the same size
as Source, with a fixed random seed for each problem.

Source, All-state, and Random share the readout model, neutral
synthesis prompt, and decoding settings, and invoke synthesis
even for a singleton. The neutral prompt removes the original
description of candidates as refinement-maximal, making the
instruction applicable to all three candidate sets.
All variants share the input-context and maximum-output limits;
all candidates fit without truncation.

\begin{table}[!htbp]
\centering
\caption{
Final-answer accuracy (\%) under controlled readout variants
with Qwen3 backbones. Native denotes the original
\textsc{LoRIT} readout. Source, All-state, and Random share
the same neutral synthesis prompt and differ only in the
candidate set.
}
\label{tab:r1_readout_accuracy1}
\vspace{3pt}

\small
\renewcommand{\arraystretch}{1.08}
\setlength{\tabcolsep}{6pt}

\begin{tabular}{llcccc}
\toprule
Backbone & Dataset & Native & Source & All-state & Random \\
\midrule
0.6B & GSM-Hard
& 37.23 & \textbf{39.43} & 33.87 & 31.25 \\
0.6B & GPQA
& 26.26 & \textbf{28.28} & 20.20 & 20.71 \\
\midrule
1.7B & GSM-Hard
& 64.31 & \textbf{64.88} & 62.09 & 61.11 \\
1.7B & GPQA
& \textbf{43.94} & 42.93 & 40.40 & 39.39 \\
\midrule
8B & GSM-Hard
& \textbf{72.30} & 71.97 & 68.87 & 68.05 \\
8B & GPQA
& 55.56 & \textbf{56.06} & 50.51 & 52.02 \\
\bottomrule
\end{tabular}
\end{table}

\textbf{Source-component selection improves synthesis accuracy
across all six settings.} In
Table~\ref{tab:r1_readout_accuracy1}, Source exceeds All-state
by 2.53--8.08 percentage points and Random by 3.54--8.18
points. Its advantage over Random shows the value of the
topology-based candidate choice at the same candidate count.
The native \textsc{LoRIT} readout also exceeds All-state by
2.22--6.06 points across the six settings.

\paragraph{Correct-answer retention and singleton handling.}
We measure correct-answer retention as the fraction of
problems whose source pool retains at least one correct
answer, among problems with a correct answer in the full
final-state pool. \textbf{Retention ranges from 92.2\% to
98.4\%} (Table~\ref{tab:r1_readout_diagnostics1}). On the
remaining 1.6--7.8\% of these problems, selection removes
all correct candidates.

A singleton denotes a source pool containing exactly one
agent state. We compare directly returning that state's
answer with applying the neutral synthesis prompt to it,
using the same singleton problems for both conditions.
\textbf{Direct return matches or exceeds synthesis accuracy
in five of six settings.} These results support direct
return as the default singleton readout, saving an additional
synthesis call.

\begin{table}[!htbp]
\centering
\caption{
Correct-answer retention, singleton handling, and readout
cost. Retention is measured among problems whose full final-state
pool contains at least one correct answer. Singleton accuracy
compares direct return and neutral synthesis on the same
problems with exactly one selected state. Readout tokens
include input and output tokens, averaged over all evaluation
problems, and are reported in thousands (K).
}
\label{tab:r1_readout_diagnostics1}
\vspace{3pt}

\small
\renewcommand{\arraystretch}{1.08}
\setlength{\tabcolsep}{5pt}

\resizebox{\linewidth}{!}{
\begin{tabular}{llccc}
\toprule
Backbone & Dataset
& \shortstack{Retention\\(\%)}
& \shortstack{Singleton accuracy (\%)\\Direct / Synthesis}
& \shortstack{Readout tokens (K)\\Source / All-state} \\
\midrule
0.6B & GSM-Hard & 98.0 & 47.82 / 39.46 & 0.89 / 1.21 \\
0.6B & GPQA     & 92.2 & 34.29 / 28.57 & 1.16 / 1.49 \\
\midrule
1.7B & GSM-Hard & 97.1 & 71.84 / 72.99 & 1.05 / 1.50 \\
1.7B & GPQA     & 94.8 & 39.58 / 37.50 & 1.68 / 2.14 \\
\midrule
8B & GSM-Hard   & 94.3 & 72.73 / 71.09 & 2.05 / 3.32 \\
8B & GPQA       & 98.4 & 60.87 / 60.87 & 3.53 / 5.31 \\
\bottomrule
\end{tabular}
}
\end{table}

\textbf{Source selection also reduces readout token consumption.}
Under the shared synthesis procedure, Source uses
21.5--38.3\% fewer readout tokens than All-state while
achieving higher final-answer accuracy in every setting.
\par
\endgroup

\begingroup
\subsection{Lazy Evaluation of Refinement Relations}
\label{app:lazy_judgments}

Exhaustive topology induction evaluates all $N(N-1)$ directed
agent pairs at each round. We introduce lazy evaluation to reduce
these judgment calls once the execution graph is fully determined.
The optimization retains the same agents, refinement criterion,
topology construction, update procedure, and readout rule.
The refinement judge uses temperature $0$ and evaluates each directed
pair independently. The equivalence result below conditions on fixed
pairwise verdicts for the current reasoning states.

\paragraph{Stopping criterion.}
At a fixed topology induction, let $P$ be the set of pairs already
judged positive and $U$ the set of unqueried ordered pairs.
Pairs judged negative are excluded from both sets.
Define two graphs on the same agent set:
\[
    \mathcal D^{-}=(\mathcal V,P),
    \qquad
    \mathcal D^{+}=(\mathcal V,P\cup U).
\]
They assign every unqueried relation a negative or positive verdict,
respectively. Let $\Phi(\mathcal D)$ denote the original
\textsc{LoRIT} execution-graph construction: retain the original
intra-SCC edges and expand each edge of the transitively reduced
condensation graph into all-to-all connections between its agents.

Lazy evaluation updates $P$ and $U$ as verdicts are obtained and
stops when
\[
    E\!\left(\Phi(\mathcal D^{-})\right)
    =
    E\!\left(\Phi(\mathcal D^{+})\right).
\]
This test compares the complete directed execution-edge sets.
When they agree, the common graph is returned; otherwise, further
pairs are evaluated. The test uses only graph operations and
succeeds at the latest when $U=\varnothing$.

\begin{table}[!htbp]
\centering
\caption{
Accuracy and inference cost with Qwen3-8B on GSM-Hard and GPQA.
Both \textsc{LoRIT} configurations use eight agents.
Lazy judgments stop once the execution graph is fully determined;
the lazy configuration is independently rerun with fresh reasoning
samples. We report accuracy (\%) and average total input and output
tokens per problem (K), including all inference stages.
T/A is Tokens (K) divided by accuracy in percentage units;
lower is better.
}
\label{tab:lazy_judgment_cost}
\vspace{3pt}
\small
\renewcommand{\arraystretch}{1.08}
\setlength{\tabcolsep}{4pt}
\setlength{\aboverulesep}{0pt}
\setlength{\belowrulesep}{0pt}
\resizebox{\linewidth}{!}{%
\begin{tabular}{lcccccc}
\toprule
& \multicolumn{3}{c}{\cellcolor{gray!20}\textbf{GSM-Hard}}
& \multicolumn{3}{c}{\cellcolor{gray!20}\textbf{GPQA}} \\
\cmidrule(lr){2-4}\cmidrule(lr){5-7}
Method
& Acc. & Tokens (K) & T/A $\downarrow$
& Acc. & Tokens (K) & T/A $\downarrow$ \\
\midrule
G-Designer
& 65.47 & 10.2 & \textbf{0.156}
& 45.96 & 14.8 & \textbf{0.322} \\
TopoDIM
& 59.59 & 9.7 & 0.163
& 39.39 & 17.6 & 0.447 \\
MacNet
& 66.07 & 17.9 & 0.271
& 43.94 & 28.4 & 0.646 \\
SelfOrg
& 66.81 & 26.7 & 0.400
& 50.51 & 42.2 & 0.835 \\
\midrule
\textsc{LoRIT} (exhaustive judgments)
& \textbf{72.30} & 25.3 & 0.350
& 55.56 & 41.9 & 0.754 \\
\textsc{LoRIT} (lazy judgments)
& 71.86 & 19.1 & 0.266
& \textbf{56.06} & 30.5 & 0.544 \\
\bottomrule
\end{tabular}%
}
\end{table}

\paragraph{Proposition (Exactness of lazy evaluation).}
\emph{Every completion $\mathcal D=(\mathcal V,E)$ satisfying
$P\subseteq E\subseteq P\cup U$ induces the same execution graph
if and only if
$E(\Phi(\mathcal D^{-}))=E(\Phi(\mathcal D^{+}))$.
Under this condition, all completions also induce the same
source-component readout pool.}

\begin{proof}
Necessity follows because $\mathcal D^{-}$ and $\mathcal D^{+}$
are both completions consistent with the observed verdicts.

For sufficiency, suppose their execution-edge sets agree.
The reachability-preservation property of $\Phi$, established in
Appendix~\ref{app:proofs}, implies
\[
    \operatorname{Reach}(\mathcal D^{-})
    =
    \operatorname{Reach}(\mathcal D^{+}).
\]
Every completion satisfies
\[
    \operatorname{Reach}(\mathcal D^{-})
    \subseteq
    \operatorname{Reach}(\mathcal D)
    \subseteq
    \operatorname{Reach}(\mathcal D^{+}).
\]
Hence all completions have the same reachability relation, SCC
partition, and quotient partial order. Their component-level cover
edges, and the corresponding all-to-all expansions, are identical.

Moreover, no unqueried edge can lie within one of these common SCCs.
Such an edge would be retained in $\Phi(\mathcal D^{+})$ but absent
from $\Phi(\mathcal D^{-})$, contradicting the assumed equality.
The intra-SCC edges are therefore fixed as well. Both parts of the
execution graph are identical for every completion.

The common SCC partition and quotient order also determine the same
source components, and therefore the same readout candidate pool.
\end{proof}

\paragraph{Equivalence across reasoning updates.}
The update procedure in Algorithm~\ref{alg:lorit} receives the
incoming agent states specified by the execution graph.
With shared initialization, fixed corresponding judgment outcomes,
identical state ordering, and matched random draws for corresponding
generation calls, the certified graph yields the same update inputs
and revised states as exhaustive evaluation. Applying the same
argument at each topology induction preserves the reasoning
trajectory, structural early-stopping decision, and final readout.
Thus, lazy evaluation reduces judgment calls while preserving the
execution of refinement-based collaboration under these conditions.

\paragraph{Accuracy and token consumption.}
We evaluate the optimization with eight Qwen3-8B agents and the
Qwen3-8B refinement judge on GSM-Hard and GPQA.
The lazy configuration is independently rerun with fresh reasoning
samples. Table~\ref{tab:lazy_judgment_cost} reports accuracy and
average total input and output tokens across all inference stages.
We also report the four baselines used in the inference-cost
comparison. T/A divides tokens in thousands by accuracy expressed
as a percentage.

\textbf{Lazy evaluation reduces total token consumption by
24.5\% on GSM-Hard and 27.2\% on GPQA.}
Accuracy changes by $-0.44$ and $+0.50$ percentage points,
respectively, in the independent rerun, and remains above all
four compared baselines. The optimized T/A values are 0.266
and 0.544, placing them between G-Designer/TopoDIM and
MacNet/SelfOrg on both benchmarks.
These results demonstrate an implementation-level reduction
in inference overhead while retaining high task accuracy.
\par
\endgroup

\end{document}